\documentclass[letterpaper]{article} % DO NOT CHANGE THIS
\usepackage[preprint]{aaai2027}
\usepackage[hyphens]{url}
\usepackage{graphicx}
\usepackage{natbib}
\usepackage{caption}
\usepackage{booktabs}
\usepackage{amsmath}
\usepackage{xcolor}
\usepackage{amssymb}
\newcommand{\cmark}{\ensuremath{\checkmark}}
\newcommand{\xmark}{--}

\usepackage{multirow}
\usepackage{makecell}

\usepackage{colortbl}

\title{Don't Lose It, Reuse It: \\ Your ViT Is Secretly a Zero-Shot Visual Anomaly Detector}
\author{
    Yi Gong\equalcontrib\textsuperscript{\rm 1},
    Weijia Kong\equalcontrib\textsuperscript{\rm 1},
    Jiameng Zhang\textsuperscript{\rm 1},
    Yuxuan Cai\textsuperscript{\rm 2},\\
    Xinwei He\textsuperscript{\rm 1}\corresponding,
    Xiang Bai\textsuperscript{\rm 2}
}
\affiliations{
    \textsuperscript{\rm 1}Huazhong Agricultural University, Wuhan, China\\
    \textsuperscript{\rm 2}Huazhong University of Science and Technology, Wuhan, China\\
    \{ygong,wjkong\}@webmail.hzau.edu.cn, xwhe@mail.hzau.edu.cn
}

\begin{document}
\maketitle

\begin{abstract}
Zero-shot anomaly detection (ZSAD) offers a promising path towards detecting anomalies without target-domain training data. 
Existing approaches rely heavily on pretrained vision-language models with rich text-aligned priors and necessitate a text encoder for semantic-level normal–abnormal discrimination, incurring heavy computational overhead and fragile cross-modal transfer in the target domain.
In this paper, we introduce GLP-AD, a novel framework that operates purely in visual feature space to achieve efficient and robust zero-shot anomaly discrimination without text priors.
Built solely on a frozen pretrained visual encoder, GLP-AD fully leverages native patch and $\mathtt{[CLS]}$ tokens within the vision blocks to supply both local and global evidence. 
To this end, we propose a simple but effective module named Glocal Refiner, which learns to update a local prototype from patch residuals and a global prototype from global context, and thus comprehensively captures normal patterns in both local and global manners. 
Additionally, we design a Global Voter that effectively aggregates multi-layer $\mathtt{[CLS]}$ tokens as evidence for the image-level anomaly score.
Extensive experiments across six industrial and four medical benchmarks show that GLP-AD achieves superior ZSAD performance against state-of-the-art methods while offering considerably better efficiency.
\end{abstract}

\begin{links}
    \link{Code}{https://github.com/G0ngYi/GLP-AD}
\end{links}

\section{Introduction}

Visual anomaly detection seeks to identify abnormal images and localize anomalous regions~\cite{anomalygpt,mmrd,cpkd}.
It plays a vital role in numerous applications such as industrial inspection~\cite{mvtec,visa} and medical image analysis~\cite{busi,isic}.
Conventional methods typically assume free access to training data from the target domain. 
However, this assumption may fail in practice, hindered by \emph{privacy restrictions} and \emph{cold-start scenarios} stemming from a lack of data for new manufacturing lines or disease categories.
Therefore, Zero-shot anomaly detection (ZSAD), which reduces this dependence on target-domain data, is emerging as an active research area in both academia and industry. 

\begin{figure}[t]
\centering
\includegraphics[width=\linewidth]{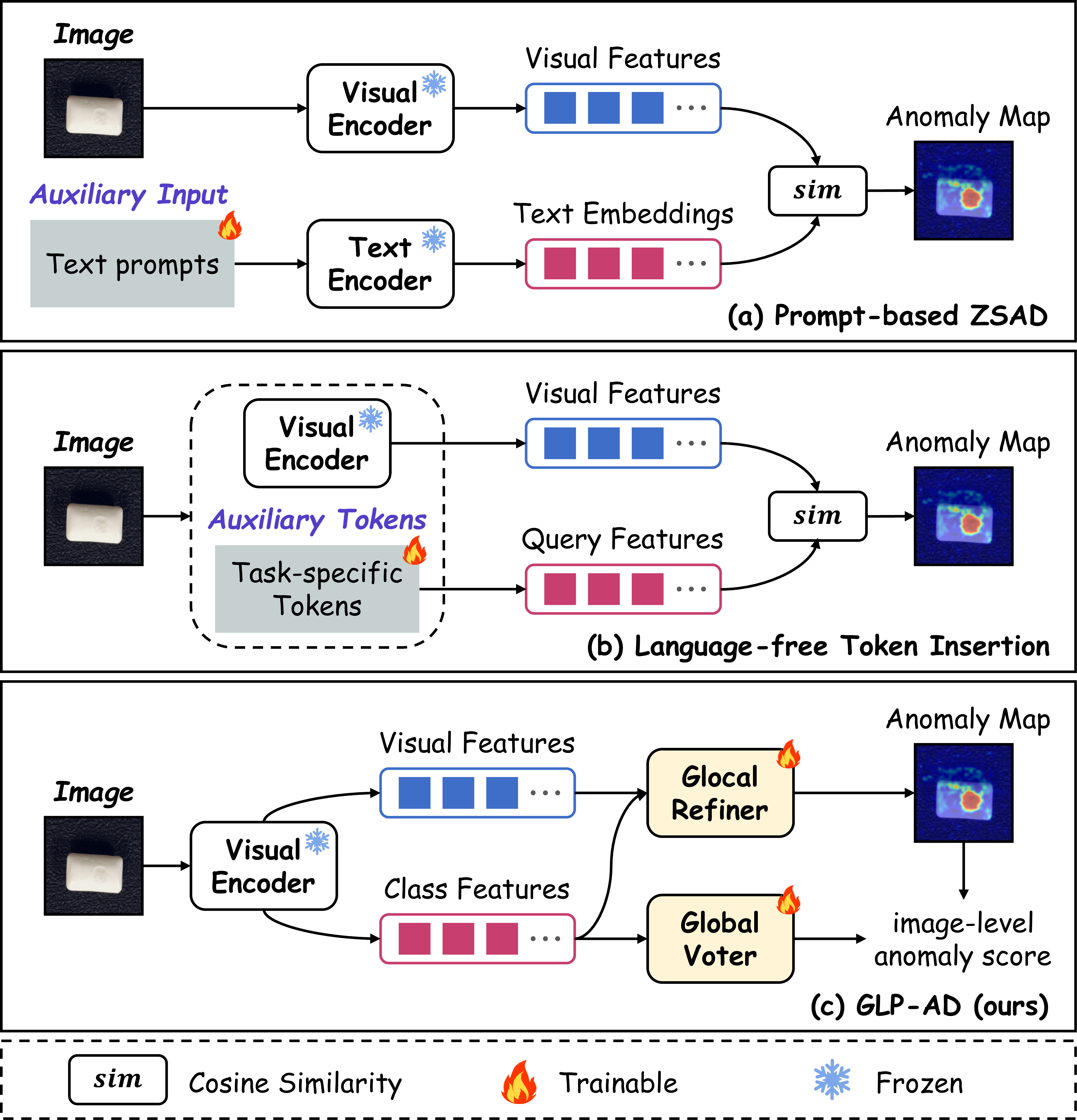}
\caption{Comparison of ZSAD paradigms.
(a) Prompt-based methods derive anomaly semantics from text prompts.
(b) Token-insertion methods add learnable normal and abnormal tokens to the
frozen ViT.
(c) GLP-AD preserves the native token sequence and uses the Glocal Refiner for localization and the Global Voter for image-level prediction.}
\label{fig:paradigm_comparison}
\end{figure}

Recent ZSAD methods follow two broad paradigms.
Vision--language methods transfer anomaly knowledge through image--text alignment. Beyond hand-crafted or class-agnostic prompts~\cite{winclip,anomalyclip}, recent approaches exploit online
rarity estimation~\cite{rareclip}, frequency-aware adaptation~\cite{feclip}, defect-type supervision~\cite{multiads}, visually guided prompt mixtures and high-order prompt learning~\cite{promptmoe,hipl}, dynamic local visual prompting~\cite{dlvpclip}, and patch-specialized experts~\cite{moeclip}.
Anomaly-OV further extends zero-shot anomaly analysis from detection and localization to multimodal
reasoning~\cite{anomalyov}.
In parallel,  a growing body of language-free approaches exploits diffusion-based representations, hierarchical visual experts, foundation-model
adaptation, or learnable tokens inserted into frozen visual transformers~\cite{dzad,anomalymoe,anomalyvfm,visualad}.
These developments show that the key design choice is no longer merely whether language is used, but where anomaly-specific adaptation is introduced and how local and global evidence are coordinated.

We instead study whether the native patch and $\mathtt{[CLS]}$ tokens of a frozen visual transformer can be directly reused for both dense localization and image-level anomaly assessment, without modifying the backbone token sequence or introducing a separate generative or multi-expert system.
This setting preserves the original visual-token sequence and places all anomaly-specific learning outside the frozen backbone.

To this end, we propose GLP-AD. Its Glocal Refiner conditions a global prototype on image-level CLS context and patch-specific local prototypes on residual evidence, and combines their similarity responses for dense anomaly localization. 
Its Global Voter independently aggregates multi-layer CLS evidence for image-level prediction, avoiding exclusive reliance on anomaly-map pooling. Thus, GLP-AD separates the evidence used for pixel-level localization from the complementary evidence used for image-level assessment while reusing only native visual tokens.

Across six industrial and four medical benchmarks, our GLP-AD demonstrates superior ZSAD performance on unseen target domain datasets. With the CLIP backbone, GLP-AD achieves 98.0\% image-level AUROC and 98.5\% pixel-level AUROC on the industrial DTD-Synthetic benchmark. 

Our contributions are summarized as follows:
\begin{enumerate}
\item We propose a native-token ZSAD framework that preserves the original token sequence of a frozen visual transformer and performs all anomaly-specific learning in external modules, rather than relying on inserted task tokens, diffusion inference, or a multi-expert backbone.

\item We introduce two modules with distinct prediction roles. The Glocal Refiner coordinates CLS-conditioned global context and patch-wise residual evidence for dense localization, while the Global
Voter independently aggregates multi-layer CLS evidence for image-level assessment.

\item We evaluate GLP-AD across six industrial and four medical datasets, and provide component, loss, layer, prototype-update, and similarity-fusion analyses.
\end{enumerate}

\section{Related Work}

\noindent\textbf{Visual Anomaly Detection.}
Traditional industrial anomaly detection generally learns category-specific normality or defect representations from target-domain data. 
Embedding-based methods such as PaDiM~\cite{padim}, PatchCore~\cite{patchcore}, and CS-Flow~\cite{csflow} compare test features with normal feature distributions, while discriminative and
reconstruction-based methods construct synthetic defects or identify anomalies through reconstruction discrepancies~\cite{cutpaste,draem,memae,ocgan}.
Recent work extends this setting from several perspectives.
HypAD~\cite{hypad} optimizes anomaly representations in hyperbolic space, whereas GLASS~\cite{glass} jointly synthesizes global feature-level and local image-level anomalies. SegAD~\cite{segad} studies supervised anomaly detection for complex industrial images.
Real-IAD~\cite{realiad} and 3CAD~\cite{threecad} introduce larger and more realistic industrial benchmarks. 
ReMP-AD~\cite{rempad} studies few-shot industrial anomaly detection.
These methods strengthen target-specific, supervised, or reference-assisted industrial inspection. 
In contrast, GLP-AD follows a different zero-shot protocol: its anomaly-specific modules are learned on an auxiliary
source dataset and transferred to disjoint targets without target-domain optimization or reference samples.

\noindent\textbf{Zero-shot Anomaly Detection.} ZSAD aims to detect anomalies for an unseen target domain without training data. 
A dominant research line~\cite{rareclip, feclip,multiads,promptmoe,hipl,dlvpclip,moeclip,anomalyov,iadr1} builds on the strong text-aligned visual priors within vision-language models such as CLIP~\cite{clip}. For instance, WinCLIP~\cite{winclip} uses hand-crafted prompt ensembles, whereas
AnomalyCLIP~\cite{anomalyclip} learns object-agnostic normal and abnormal prompts. Later methods improve prompt adaptation or cross-modal alignment through task-specific prompt granularities~\cite{tps}, probabilistic prompt spaces~\cite{bayespfl}, anomaly-aware textual
anchors~\cite{aaclip}, and lightweight visual and textual adapters~\cite{adaptclip}.
Despite promising results, their dependence on text encoders and cross-modal alignment introduces additional computation and a potential source of transfer mismatch.
In contrast, the recent language-free methods circumvent text semantics: DZAD~\cite{dzad} uses diffusion for anomaly mapping, AnomalyMoE~\cite{anomalymoe} employs hierarchical visual experts, AnomalyVFM~\cite{anomalyvfm} adapts vision foundation models, and VisualAD~\cite{visualad} learns anomaly tokens in a frozen ViT.
GLP-AD instead preserves the native token sequence and performs anomaly-specific learning in two lightweight external modules, without diffusion inference, specialized experts, or inserted extra task tokens.

\section{Method}

\begin{figure*}[!t]
\centering
\includegraphics[width=\textwidth,height=0.50\textheight,keepaspectratio]{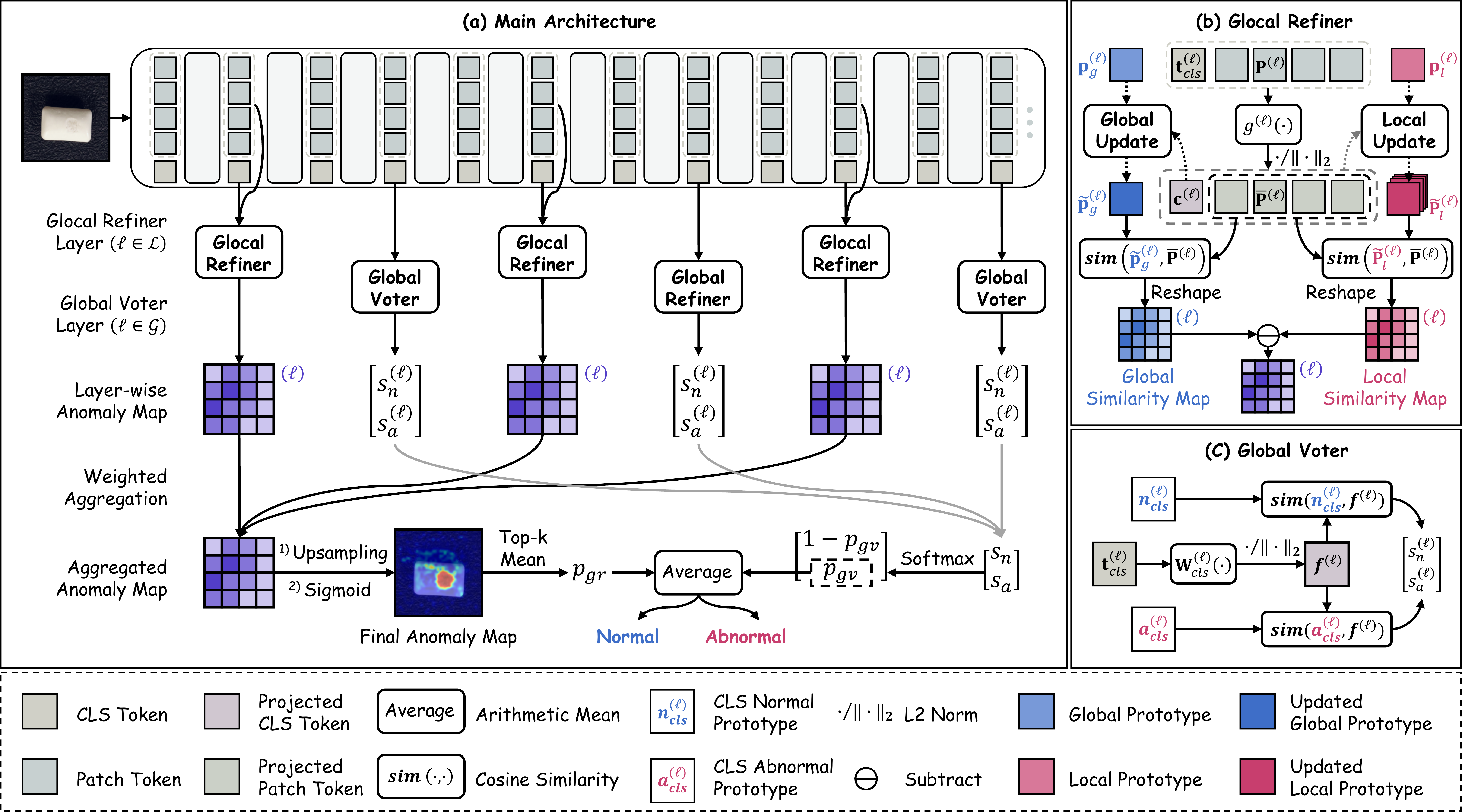}
\caption{Overview of GLP-AD.
(a) A frozen ViT exposes native patch and $\mathtt{[CLS]}$ tokens from selected layers to two external prediction branches. 
(b) The Glocal Refiner produces layer-wise anomaly maps with two learnable global and local prototypes to collect local and global evidence.
In parallel, (c) the Global Voter aggregates layer-wise normal/abnormal evidence from multi-layer $\mathtt{[CLS]}$ features for further enhancement.
}
\label{fig:framework}
\end{figure*}

\subsection{Problem Statement}

We follow a supervised-source zero-shot anomaly detection (ZSAD) protocol~\cite{anomalyclip,visualad}. Let $\mathcal{D_s}=\{(X_j,Y_j,y_j)\}_{j=1}^{N_s}$ denote an auxiliary source dataset, where $X_j\in\mathbb R^{H\times W\times 3}$ denotes the input image, $Y_j\in\{0,1\}^{H\times W}$  is its pixel-level anomaly mask, and $y_j\in\{0,1\}$ is its image-level label. The model is trained using only $\mathcal{D_s}$ and is subsequently evaluated on a disjoint target dataset $\mathcal{D_t}$. Given a target image $I$, the model predicts a pixel-level
anomaly probability map $\mathbf{M}\in[0,1]^{H\times W}$ and an image-level anomaly score $s\in[0,1]$.

\subsection{Overview} 
Figure~\ref{fig:framework} illustrates GLP-AD. Given an input image, a frozen ViT extracts native patch and \(\mathtt{[CLS]}\) features from selected layers.
The Glocal Refiner converts these features into a dense anomaly map and a map-derived image probability, while the Global Voter aggregates multi-layer \(\mathtt{[CLS]}\) evidence into a complementary image-level probability.
All anomaly-specific parameters remain outside the frozen backbone, and the two image-level probabilities are fused during inference.

\subsection{Glocal Refiner}

Local defects and image-wide appearance changes induce distinct patterns in patch features.
The Glocal Refiner decomposes each projected patch representation into image-level context and patch-specific residual evidence.
Image-level context conditions a global prototype, and patch-specific residual evidence conditions a local prototype.
Their similarity difference defines a layer-wise anomaly map.

\noindent\textbf{Step 1: feature projection and normalization.}
For each selected layer \(\ell\in\mathcal{L}\), we denote
$\mathbf{P}^{(\ell)}
=
[\mathbf{p}_{i}^{(\ell)}]_{i=1}^{N_{p}}
\in \mathbb{R}^{N_{p}\times d_{\ell}}$
as the native patch-token sequence, with \(N_p=H_pW_p\).
The layer-specific projection MLP
\(
g^{(\ell)}:\mathbb{R}^{d_{\ell}}\rightarrow\mathbb{R}^{D}
\)
maps both token types into a shared \(D\)-dimensional feature space.
Applying \(g^{(\ell)}\) to each patch token and performing \(\ell_2\)
normalization yields:
\begin{equation}
    \bar{\mathbf{p}}_{i}^{(\ell)}
    =
    \frac{
        g^{(\ell)}(\mathbf{p}_{i}^{(\ell)})
    }{
        \left\lVert
            g^{(\ell)}(\mathbf{p}_{i}^{(\ell)})
        \right\rVert_{2}
    },
    \quad i=1,\ldots,N_{p}.
    \label{eq:patch-projection}
\end{equation}
We define \(
\bar{\mathbf{P}}^{(\ell)}
=
[\bar{\mathbf{p}}_{i}^{(\ell)}]_{i=1}^{N_{p}}
\)
for the projected patch sequence.
The same projection is applied to map the \(\mathtt{[CLS]}\) token $\mathbf{t}_{\mathrm{cls}} \in \mathbb{R}^{d_{\ell}}$, followed by \(\ell_2\)
normalization, deriving the global normalized center $\mathbf{c}^{(\ell)}$:
\begin{equation}
    \mathbf{c}^{(\ell)}
    =
    \frac{
        g^{(\ell)}
        \bigl(\mathbf{t}_{\mathrm{cls}}^{(\ell)}\bigr)
    }{
        \left\lVert
            g^{(\ell)}
            \bigl(\mathbf{t}_{\mathrm{cls}}^{(\ell)}\bigr)
        \right\rVert_{2}
    }.
    \label{eq:global-center}
\end{equation}
\noindent\textbf{Step 2: prototype update.}
At each selected layer, the refiner maintains two complementary trainable base prototypes: a \textbf{global} prototype
\(\mathbf{p}_{g}^{(\ell)}\in\mathbb{R}^{D}\) and a \textbf{local} prototype
\(\mathbf{p}_{l}^{(\ell)}\in\mathbb{R}^{D}\).
The global prototype provides a shared reference for all patches in an image, whereas the local prototype is adapted separately for each patch.
Rather than using these base prototypes as fixed references, the refiner dynamically updates them according to the global context and local residual evidence of each input image.

For the global prototype, we use a \textbf{Global Update} submodule to accumulate the normalized feature center \(\mathbf{c}^{(\ell)}\) at layer \(\ell\).
A learned global update mapping
\(\mathbf{W}_{g}^{(\ell)}:
\mathbb{R}^{D}\rightarrow\mathbb{R}^{D}\)
transforms this feature center into a shared update, which is updated to the global prototype with a learned scalar factor \(\varepsilon_{g}^{(\ell)}\):
\begin{equation}
\left\{
\begin{aligned}
    \Delta\mathbf{p}_{g}^{(\ell)} &= \mathbf{W}_{g}^{(\ell)}\,\mathbf{c}^{(\ell)}, \\[4pt]
    \tilde{\mathbf{p}}_{g}^{(\ell)} &=
    \frac{
        \mathbf{p}_{g}^{(\ell)} + \varepsilon_{g}^{(\ell)} \Delta\mathbf{p}_{g}^{(\ell)}
    }{
        \left\lVert
            \mathbf{p}_{g}^{(\ell)} + \varepsilon_{g}^{(\ell)} \Delta\mathbf{p}_{g}^{(\ell)}
        \right\rVert_2
    }.
\end{aligned}
\right.
\end{equation}
We then renormalize the updated prototype to unit length, ensuring that it remains on the hypersphere and preserves metric consistency in the feature space.

% \begin{equation}
%     \Delta\mathbf{p}_{g}^{(\ell)}
%     =
%     \mathbf{W}_{g}^{(\ell)}
%     \mathbf{c}^{(\ell)}.
%     \label{eq:global-prototype-update}
% \end{equation}
% With a learned scalar factor
% \(\varepsilon_{g}^{(\ell)}\), the refined global prototype is
% \begin{equation}
%     \tilde{\mathbf{p}}_{g}^{(\ell)}
%     =
%     \frac{
%         \mathbf{p}_{g}^{(\ell)}
%         +
%         \varepsilon_{g}^{(\ell)}
%         \Delta\mathbf{p}_{g}^{(\ell)}
%     }{
%         \left\lVert
%             \mathbf{p}_{g}^{(\ell)}
%            +
%           \varepsilon_{g}^{(\ell)}
%            \Delta\mathbf{p}_{g}^{(\ell)}
%        \right\rVert_{2}
%    }.
%    \label{eq:refined-global-prototype}
% \end{equation}

For the local prototype, we use a \textbf{Local Update} submodule. 
We first subtract the global center \(\mathbf{c}^{(\ell)}\) from each projected patch feature to obtain a patch-specific residual: 
\begin{equation}
\boldsymbol{\delta}_{i}^{(\ell)}
=
\bar{\mathbf{p}}_{i}^{(\ell)} - \mathbf{c}^{(\ell)}.
\end{equation}
This residual suppresses image-level commonality and preserves local deviations. A learned projection \(\mathbf{W}_{l}^{(\ell)}:\mathbb{R}^{D}\to\mathbb{R}^{D}\) then maps each \emph{residual} to a patch-dependent update, modulated by a learnable scalar \(\varepsilon_{l}^{(\ell)}\). The refined local prototype for patch \(i\) is obtained as:
\begin{equation}
\left\{
\begin{aligned}
    \Delta\mathbf{p}_{l,i}^{(\ell)} &= \mathbf{W}_{l}^{(\ell)}\,\boldsymbol{\delta}_{i}^{(\ell)}, \\[4pt]
    \tilde{\mathbf{p}}_{l,i}^{(\ell)} &=
    \frac{
        \mathbf{p}_{l}^{(\ell)} + \varepsilon_{l}^{(\ell)} \Delta\mathbf{p}_{l,i}^{(\ell)}
    }{
        \left\lVert
            \mathbf{p}_{l}^{(\ell)} + \varepsilon_{l}^{(\ell)} \Delta\mathbf{p}_{l,i}^{(\ell)}
        \right\rVert_2
    }.
\end{aligned}
\right.
\end{equation}
The second equation applies a residual correction to the base local prototype, followed by \(\ell_2\)-normalization to maintain unit-norm consistency. Since the update depends on \(\boldsymbol{\delta}_{i}^{(\ell)}\), each patch obtains its own refined prototype, enabling spatially adaptive anomaly scoring.

The refined global prototype provides a shared image-level reference, while the patch-dependent local prototypes provide spatially adaptive evidence.
% The second equation applies a residual correction followed by \(\ell_2\)-normalization.
% Because the update depends on \(\boldsymbol{\delta}_{i}^{(\ell)}\), each patch obtains a distinct local prototype for spatially adaptive scoring.
% The global prototype provides a shared image-level reference, while the local prototypes provide patch-specific evidence.

\noindent\textbf{Step 3: similarity fusion and anomaly-map generation.}
The updated local and global prototypes define patch-wise local and global similarity responses. Their default subtractive fusion is
\begin{equation}
s_i^{(\ell)}
=
\left\langle
\bar{\mathbf{p}}_i^{(\ell)},
\tilde{\mathbf{p}}_{l,i}^{(\ell)}
\right\rangle
-
\left\langle
\bar{\mathbf{p}}_i^{(\ell)},
\tilde{\mathbf{p}}_{g}^{(\ell)}
\right\rangle,
\label{eq:glocal_subtraction}
\end{equation}
where the inner products are equivalent to cosine similarity because all
features and prototypes are normalized.
Let \(\mathbf{S}_{l}^{(\ell)}\) and \(\mathbf{S}_{g}^{(\ell)}\) collect the
first and second similarity terms over all patches, respectively.
The layer-wise anomaly map is then
\begin{equation}
\mathbf{M}^{(\ell)}
=
\operatorname{Reshape}_{H_p\times W_p}
\left(
\mathbf{S}_{l}^{(\ell)}
-
\mathbf{S}_{g}^{(\ell)}
\right).
\label{eq:layer-anomaly-map}
\end{equation}
The global term suppresses regions well explained by image-level context, allowing the local term to emphasize residual deviations.

\noindent\textbf{Remarks.}
Selected transformer layers encode different and complementary spatial and semantic evidences.
We propose to dynamically combine them for  more reliable results.
Specifically, we assign a learnable scalar \(\gamma_{\ell}\) to each layer and then normalize them via softmax for aggregation:
\begin{equation}
    w_{\ell}
    = \frac{\exp(\gamma_{\ell})}
    {\sum_{r\in\mathcal{L}}\exp(\gamma_{r})},
    \qquad \ell\in\mathcal{L}.
    \label{eq:refiner-layer-weight}
\end{equation}
% The cardinality \(|\mathcal{L}|\) assigns unit weight to each layer under a uniform
% softmax distribution.
The aggregated anomaly map can be defined as:
\begin{equation}
    \mathbf{M}_{\mathrm{agg}}
    =
    \sum_{\ell\in\mathcal{L}}
    w_{\ell}\mathbf{M}^{(\ell)},
    \label{eq:aggregate-anomaly-map}
\end{equation}

Finally, the anomaly probability map is obtained by upsampling \(\mathbf{M}_{\mathrm{agg}}\) to the original resolution \(H\times W\) using \(\mathcal{U}_{H\times W}(\cdot)\), followed by a sigmoid activation \(\sigma(\cdot)\):
\begin{equation}
    \mathbf{M}
    =
    \sigma\!\left(
        \mathcal{U}_{H\times W}(\mathbf{M}_{\mathrm{agg}})
    \right).
    \label{eq:final-anomaly-map}
\end{equation}

\subsection{Global Voter}
Image-level anomalies may manifest as
distributed semantic changes that cannot be fully summarized by only the strongest spatial responses of $\mathbf{M}$. 
To provide complementary image-level evidence, the Global Voter aggregates
native \(\mathtt{[CLS]}\) tokens from a set of selected ViT layers
\(\mathcal{G}\).

For each \(\ell\in\mathcal{G}\), a learned matrix
\(\mathbf{W}_{\mathrm{cls}}^{(\ell)}\in\mathbb{R}^{D\times d_{\ell}}\)
projects and normalizes the corresponding \(\mathtt{[CLS]}\) token:
\begin{equation}
    \mathbf{f}^{(\ell)}
    =
    \frac{
        \mathbf{W}_{\mathrm{cls}}^{(\ell)}
        \mathbf{t}_{\mathrm{cls}}^{(\ell)}
    }{
        \left\lVert
            \mathbf{W}_{\mathrm{cls}}^{(\ell)}
            \mathbf{t}_{\mathrm{cls}}^{(\ell)}
        \right\rVert_{2}
    }.
    \label{eq:cls-projection}
\end{equation}
Each selected layer maintains a normal class prototype
\(\mathbf{n}_{\mathrm{cls}}^{(\ell)}\in\mathbb{R}^{D}\) and an abnormal class
prototype \(\mathbf{a}_{\mathrm{cls}}^{(\ell)}\in\mathbb{R}^{D}\).
These prototypes form a dedicated two-class prediction space for the Global
Voter.
Their cosine similarities with \(\mathbf{f}^{(\ell)}\) define the layer-wise
logits:

\begin{equation}
    \begin{bmatrix} s_n^{(\ell)} \\ s_a^{(\ell)} \end{bmatrix}
    =
    \begin{bmatrix}
          \operatorname{sim}
        \left(
            \mathbf{n}_{\mathrm{cls}}^{(\ell)},
            \mathbf{f}^{(\ell)}
        \right) \\
        \operatorname{sim}
        \left(
            \mathbf{a}_{\mathrm{cls}}^{(\ell)},
            \mathbf{f}^{(\ell)}
        \right)
    \end{bmatrix},
    \label{eq:voter-global-logits}
\end{equation}
where $\operatorname{sim}(\cdot,\cdot)$ denotes cosine similarity.

Given learnable layer-weight parameters $\boldsymbol{\eta}\in\mathbb{R}^{|\mathcal{G}|}$, the normalized aggregation weights are
\begin{equation}
\alpha_\ell = \operatorname{softmax}(\boldsymbol{\eta})_\ell.
\end{equation}
The layer-wise logits are aggregated as
\begin{equation}
\begin{bmatrix} s_n\\ s_a \end{bmatrix} = \sum_{\ell\in\mathcal{G}} \alpha_\ell
\begin{bmatrix}
s_n^{(\ell)}\\ s_a^{(\ell)}
\end{bmatrix}.
\end{equation}
Finally, the Global Voter anomaly probability is obtained as
\begin{equation}
\begin{bmatrix} 1-p_{\mathrm{gv}}\\ p_{\mathrm{gv}} \end{bmatrix} = \operatorname{softmax}
\left( \begin{bmatrix} s_n\\ s_a \end{bmatrix} \right),
\end{equation}
% where $p_{\mathrm{gv}}$ denotes the image-level anomaly probability
% produced by the Global Voter.
where \(p_{\mathrm{gv}}\) denotes image-level anomaly probability, which summarizes global semantic evidence from \(\mathtt{[CLS]}\) tokens.

\subsection{Learning Objectives and Inference}

We optimize GLP-AD in two stages with source data \((\mathbf{X},\mathbf{Y},y)\sim\mathcal{D}_{s}\).
Given predicted anomaly map \(\mathbf{M}\) for $X$, we first summarize its strongest localized
responses using top-\(k\) mean pooling \(k=\lceil0.01HW\rceil\). 
Let \(M_{(i)}\) denote the \(i\)-th largest entry of \(\mathbf{M}\).
The map-derived image-level anomaly probability is defined as
\begin{equation}
    p_{\mathrm{gr}}
    =
    \frac{1}{k}
    \sum_{i=1}^{k} M_{(i)}.
    \label{eq:map-image-score}
\end{equation}
Thus, \(p_{\mathrm{gr}}\) summarizes the strongest localized anomaly evidence,
whereas \(p_{\mathrm{gv}}\) captures complementary image-level semantics from
multi-layer \(\mathtt{[CLS]}\) representations.

\paragraph{Stage 1: Glocal Refiner.}
Pixel- and image-level labels jointly supervise the Glocal Refiner.
Binary cross-entropy applied to the map-derived anomaly probability gives
\begin{equation}
    \mathcal{L}_{\mathrm{img}}
    =
    -\left[
        y\log p_{\mathrm{gr}}
        +(1-y)\log(1-p_{\mathrm{gr}})
    \right].
    \label{eq:image-loss}
\end{equation}

For dense supervision, we combine Focal Loss~\cite{focalloss} and Dice
Loss~\cite{diceloss}.
Let \(\mathbf{1}\in\mathbb{R}^{H\times W}\) denote the all-ones map, and let
\([\cdot,\cdot]\) denote channel-wise concatenation.
The dense objective is formulated as:
\begin{equation}
    \mathcal{L}_{\mathrm{seg}}
    =
    \mathcal{L}_{\mathrm{focal}}
    \bigl([\mathbf{1}-\mathbf{M},\mathbf{M}],\mathbf{Y}\bigr)
    +
    \mathcal{L}_{\mathrm{dice}}(\mathbf{M},\mathbf{Y}).
    \label{eq:segmentation-loss}
\end{equation}

Stage~1 updates the Glocal Refiner by minimizing
\begin{equation}
    \mathcal{L}_{\mathrm{stage1}}
    =
    \mathcal{L}_{\mathrm{img}}
    +\mathcal{L}_{\mathrm{seg}}.
    \label{eq:stage1-loss}
\end{equation}

\paragraph{Stage 2: Global Voter.}
Stage~2 keeps the visual encoder and Stage~1 Glocal Refiner fixed and updates
the Global Voter directly from the multi-layer \(\mathtt{[CLS]}\)
features of the encoder using two-class cross-entropy on the aggregated logits:
\begin{equation}
    \mathcal{L}_{\mathrm{stage2}}
    =
    \operatorname{CE}\bigl([s_{n},s_{a}],y\bigr).
    \label{eq:stage2-loss}
\end{equation}
The two-stage schedule learns localization in Stage~1 and multi-layer semantic
aggregation in Stage~2.

\noindent\textbf{Inference.}
For each target image, the Glocal Refiner outputs the anomaly map \(\mathbf{M}\)
and map-derived anomaly probability \(p_{\mathrm{gr}}\), and the Global Voter outputs
\(p_{\mathrm{gv}}\).
The map \(\mathbf{M}\) provides pixel-level localization.
The mean of the two image-level probabilities (\emph{e.g.}, $p_{\mathrm{gr}}$ and $p_{\mathrm{gv}}$) gives the final
anomaly score.
% :
%%\begin{equation}
%%     s
%%     =
%%     0.5\,p_{\mathrm{gr}}
%%     +0.5\,p_{\mathrm{gv}}.
%%     \label{eq:final-image-score}
%% \end{equation}

%% We commnted out
% The supplementary material further provides layer-wise anomaly-map visualizations and a PCA visualization of the feature space.

\section{Experiments}

\subsection{Experimental Setup}

\noindent\textbf{Datasets and Evaluation Metrics.}
We evaluate GLP-AD on six industrial benchmarks: MVTec-AD~\cite{mvtec}, VisA~\cite{visa}, BTAD~\cite{btad}, KSDD~\cite{ksdd}, DAGM~\cite{dagm}, and DTD-Synthetic~\cite{dtc}. Cross-domain medical evaluation is conducted on BUSI~\cite{busi}, OCT17~\cite{oct17}, HIS~\cite{his}, and ISIC~\cite{isic}.
The MVTec-AD-trained checkpoint is used for all target datasets other than MVTec-AD, including the medical benchmarks. MVTec-AD is evaluated with a VisA-trained checkpoint to avoid training--test overlap.
% \noindent\textbf{Evaluation Metrics.}
For image-level anomaly classification and pixel-level anomaly segmentation, we report AUROC, best F1-score across all thresholds ($F_1$-max), and average precision (AP). Pixel-level evaluation additionally includes per-region overlap (PRO).

\noindent\textbf{Implementation Details.}
Our primary experiments use CLIP ViT-L/14@336px as the visual backbone.
The Glocal Refiner takes features from layers \(\mathcal{L}=\{6,12,18,24\}\), whereas the Global Voter uses \(\mathcal{G}=\{12,15,18,21,24\}\).
We train both stages with AdamW and a batch size of 8. Stage~1 runs for three epochs when trained on MVTec-AD and two epochs when trained on VisA, while Stage~2 runs for three epochs in both settings.
We further evaluate GLP-AD with frozen DINOv2~\cite{dinov2} and RADIO~\cite{radio}. The results are reported in \textit{Supplementary Material}.

\noindent\textbf{Compared Methods.}
We compare GLP-AD with AnomalyCLIP~\cite{anomalyclip}, AdaCLIP~\cite{adaclip}, AdaptCLIP~\cite{adaptclip}, and VisualAD~\cite{visualad}.
%% Because the baseline results originate from different sources, their training datasets, optimization settings, and checkpoint-selection procedures are not fully unified. 
%% Table~\ref{tab:main_zsad} therefore compares methods under their reported protocols rather than under a controlled reimplementation. 
We provide extended comparisons with other baselines (\emph{e.g.}, WinCLIP~\cite{winclip}, APRIL-GAN~\cite{aprilgan}, and CLIP-AD~\cite{clipad}) and a backbone ablation in \textit{Supplementary Material} due to space constraints.

\subsection{Comparison with Existing Methods}
\begin{table*}[!t]
\centering
{
\fontsize{9pt}{10pt}\selectfont
\setlength{\tabcolsep}{0.85pt}

% \newcommand{\R}[1]{\textcolor{red}{#1}}
% \newcommand{\B}[1]{\textcolor{blue}{#1}}
% 重新定义 \R 为最佳（深灰色背景）
\newcommand{\R}[1]{\textbf{#1}}   % 最佳：加粗
\newcommand{\B}[1]{\underline{#1}} 
\newcommand{\tl}[1]{\textcolor{black}{#1}}

\begin{tabular*}{\textwidth}{@{\extracolsep{\fill}}
c@{\hspace{4pt}} 
c@{\hspace{8pt}} 
l
ccccc
@{}}
\toprule
Domain & Level & Dataset & AnomalyCLIP & AdaCLIP & AdaptCLIP & VisualAD & \multicolumn{1}{c}{\makecell{GLP-AD(CLIP)}} \\
\midrule

\multicolumn{3}{c}{Backbone} & \makecell{ViT-L/14@336px} & \makecell{ViT-L/14@336px} & \makecell{ViT-L/14@336px} & \makecell{ViT-L/14@336px} & \multicolumn{1}{c}{\makecell{ViT-L/14@336px}} \\
\midrule

\multirow{12}{*}{\rotatebox[origin=c]{90}{Industrial}}
& \multirow{6}{*}{\rotatebox[origin=c]{90}{Image}}
& MVTec-AD & (\tl{91.6},\tl{92.7},\tl{96.2}) & (\tl{92.0},\tl{92.7},\tl{96.4}) & (\R{93.5},\R{93.7},\R{96.8}) & (\B{92.2},\B{93.2},\tl{96.7}) & (\B{92.2},\B{93.2},\R{96.8}) \\
& & VisA & (\tl{81.0},\tl{80.3},\tl{84.4}) & (\tl{79.7},\tl{79.6},\tl{83.2}) & (\B{85.0},\B{82.9},\B{87.8}) & (\tl{84.7},\tl{82.5},\tl{87.6}) & (\R{86.5},\R{83.7},\R{89.0}) \\
& & BTAD & (\tl{88.7},\tl{86.0},\tl{90.6}) & (\tl{90.0},\tl{87.2},\tl{91.5}) & (\tl{91.0},\tl{89.5},\tl{92.3}) & (\R{94.9},\B{93.9},\B{97.0}) & (\B{94.3},\R{94.1},\R{97.8}) \\
& & KSDD & (\B{97.8},\B{89.7},\B{94.2}) & (\tl{90.3},\tl{63.1},\tl{57.3}) & (\R{98.1},\R{92.3},\R{95.8}) & (\tl{95.2},\tl{77.7},\tl{71.1}) & (\tl{97.2},\tl{84.4},\tl{90.2}) \\
& & DAGM & (\tl{98.0},\tl{90.6},\tl{92.4}) & (\B{98.3},\B{91.5},\B{94.2}) & (\tl{95.7},\tl{87.0},\tl{87.4}) & (\R{99.5},\R{95.0},\R{97.8}) & (\tl{97.7},\tl{89.9},\tl{91.1}) \\
& & DTD-Syn. & (\tl{93.7},\tl{94.3},\tl{97.4}) & (\tl{92.1},\tl{92.4},\tl{96.3}) & (\tl{96.0},\tl{95.1},\tl{98.5}) & (\B{97.5},\B{96.6},\B{99.1}) & (\R{98.0},\R{97.0},\R{99.2}) \\

\cmidrule(l{-1pt}r{-1pt}){3-8}

& \multirow{6}{*}{\rotatebox[origin=c]{90}{Pixel}}

& MVTec-AD & (\R{91.0},\tl{38.9},\tl{34.4},\tl{81.7}) & (\tl{88.5},\B{43.9},\tl{41.0},\tl{47.6}) & (\B{90.9},\tl{43.2},\tl{38.3},\tl{83.6}) & (\tl{90.8},\B{43.9},\B{41.2},\R{87.5}) & (\tl{90.8},\R{44.3},\R{43.0},\R{87.5}) \\
& & VisA & (\tl{95.4},\tl{27.6},\tl{20.7},\tl{86.4}) & (\tl{95.1},\tl{33.8},\R{29.2},\tl{71.3}) & (\tl{95.7},\tl{32.8},\tl{26.2},\tl{86.7}) & (\B{95.8},\B{34.6},\tl{28.4},\R{91.0}) & (\R{95.9},\R{34.9},\B{28.6},\R{91.0}) \\
& & BTAD & (\tl{93.0},\tl{47.1},\tl{41.5},\tl{71.0}) & (\tl{87.7},\tl{42.3},\tl{36.6},\tl{17.1}) & (\R{93.8},\tl{46.3},\tl{41.8},\tl{71.9}) & (\tl{91.1},\B{49.8},\B{43.1},\B{80.4}) & (\B{93.7},\R{50.8},\R{45.3},\R{82.2}) \\
& & KSDD & (\tl{98.0},\B{56.2},\tl{43.1},\tl{93.3}) & (\tl{87.4},\tl{15.8},\tl{6.1},\tl{62.9}) & (\B{98.1},\R{58.1},\R{58.3},\tl{92.2}) & (\tl{97.5},\tl{41.8},\tl{29.3},\B{95.3}) & (\R{98.7},\tl{52.4},\B{49.2},\R{96.6}) \\
& & DAGM & (\R{96.9},\tl{56.9},\tl{53.6},\tl{89.2}) & (\tl{88.6},\tl{48.5},\tl{42.6},\tl{37.6}) & (\tl{94.7},\tl{51.0},\tl{51.3},\tl{88.2}) & (\tl{92.2},\B{57.9},\B{56.4},\B{89.3}) & (\B{95.8},\R{58.1},\R{58.0},\R{91.9}) \\
& & DTD-Syn. & (\tl{97.5},\tl{55.8},\tl{52.5},\tl{87.9}) & (\tl{95.1},\tl{58.4},\tl{56.1},\tl{34.3}) & (\tl{97.7},\tl{63.6},\B{68.7},\tl{91.4}) & (\B{98.1},\B{64.3},\tl{65.5},\B{94.8}) & (\R{98.5},\R{69.9},\R{75.4},\R{95.2}) \\

\midrule

\multirow{5}{*}{\rotatebox[origin=c]{90}{Medical}}
& \multirow{3}{*}{\rotatebox[origin=c]{90}{Image}}

& BUSI & (\tl{75.0},\tl{90.7},\tl{92.5}) & (\tl{73.0},\tl{90.7},\tl{92.4}) & (\B{82.7},\B{92.0},\B{95.3}) & (\tl{81.9},\tl{90.8},\tl{95.0}) & (\R{85.6},\R{92.2},\R{95.5}) \\
& & OCT17 & (\tl{63.7},\tl{85.7},\tl{86.5}) & (\tl{77.3},\tl{86.1},\tl{91.8}) & (\tl{71.2},\tl{85.7},\tl{89.7}) & (\B{88.9},\B{88.2},\B{96.4}) & (\R{93.9},\R{92.1},\R{98.0}) \\
& & HIS & (\tl{55.2},\tl{66.8},\tl{56.1}) & (\tl{59.9},\tl{68.4},\tl{55.8}) & (\R{69.1},\R{72.2},\R{61.0}) & (\tl{60.1},\tl{68.9},\tl{55.9}) & (\B{64.6},\B{70.5},\B{59.3}) \\

\cmidrule(l{-1pt}r{-1pt}){3-8}

& \multirow{2}{*}{\rotatebox[origin=c]{90}{Pixel}}

& BUSI & (\tl{80.3},\tl{41.3},\tl{36.1},\tl{70.4}) & (\R{85.7},\tl{43.3},\tl{39.2},\B{70.8}) & (\tl{82.8},\B{44.8},\B{40.8},\tl{69.1}) & (\tl{71.9},\tl{34.4},\tl{27.8},\tl{65.3}) & (\B{83.3},\R{45.5},\R{42.6},\R{77.4}) \\
& & ISIC & (\tl{87.5},\tl{70.2},\tl{74.3},\tl{76.5}) & (\B{90.0},\R{73.9},\tl{77.0},\tl{75.2}) & (\R{90.9},\R{73.9},\R{80.7},\B{80.0}) & (\tl{84.0},\tl{65.1},\tl{67.7},\tl{73.2}) & (\tl{89.9},\tl{73.2},\B{78.1},\R{82.1}) \\

\bottomrule
\end{tabular*}
}
\caption{Zero-shot anomaly detection on industrial and medical benchmarks.
Metrics: image-level (AUROC, \(F_1\)-max, AP), pixel-level (AUROC, \(F_1\)-max, AP, PRO). 
% Image-level results are reported as (AUROC, $F_1$-max, AP), and pixel-level results as (AUROC, $F_1$-max, AP, PRO). 
Bold and \underline{underline} indicate the best and second-best results, respectively.}
\label{tab:main_zsad}
\end{table*}
Table~\ref{tab:main_zsad} presents comparisons with representative ZSAD methods. 
GLP-AD with CLIP-L/14 achieves 86.5\% image-level AUROC on VisA, outperforming AdaptCLIP by 1.5 points, with the best pixel-level AUROC and $F_1$-max.
On DTD-Synthetic, we yield the highest image-level AUROC and AP.
The CLIP variant achieves the best image-level results on BUSI and OCT17. 
Image-level metrics are omitted for ISIC because the split contains only anomalous images.

\begin{table}[!t]
\centering
{%
\fontsize{9pt}{10pt}\selectfont
\setlength{\tabcolsep}{0.2pt}
\begin{tabular}{@{}>{\centering\arraybackslash}p{0.185\columnwidth}>{\centering\arraybackslash}p{0.115\columnwidth}>{\centering\arraybackslash}p{0.395\columnwidth}>{\centering\arraybackslash}p{0.280\columnwidth}@{}}
\toprule
Dataset & Update & Pixel-Level & Image-Level \\
\midrule
\multirow{2}{*}{MVTec-AD} & \xmark & (90.7, 44.1, 42.7, 87.4) & (91.6, 92.9, 96.5) \\ & \cmark & (\textbf{90.8}, \textbf{44.3}, \textbf{43.0}, \textbf{87.5}) & (\textbf{91.9}, \textbf{93.1}, \textbf{96.7}) \\
\midrule
\multirow{2}{*}{VisA} & \xmark & (95.8, \textbf{35.2}, \textbf{29.4}, 90.4) & (84.5, 81.8, 87.3) \\ & \cmark & (\textbf{95.9}, 34.9, 28.6, \textbf{91.0}) & (\textbf{85.3}, \textbf{82.6}, \textbf{88.0}) \\
\midrule
\multirow{2}{*}{BTAD} & \xmark & (93.6, 50.3, 45.0, 79.8) & (92.1, 91.1, 96.4) \\ & \cmark & (\textbf{93.7}, \textbf{50.8}, \textbf{45.3}, \textbf{82.2}) & (\textbf{94.2}, \textbf{94.1}, \textbf{97.8}) \\
\midrule
\multirow{2}{*}{KSDD} & \xmark & (98.0, 48.5, 41.6, 95.9) & (95.7, 78.6, 83.7) \\ & \cmark & (\textbf{98.7}, \textbf{52.4}, \textbf{49.2}, \textbf{96.6}) & (\textbf{97.2}, \textbf{84.4}, \textbf{90.1}) \\
\midrule
\multirow{2}{*}{DAGM} & \xmark & (94.2, 56.6, 55.6, 90.1) & (96.5, 87.2, 87.6) \\ & \cmark & (\textbf{95.8}, \textbf{58.1}, \textbf{58.0}, \textbf{91.9}) & (\textbf{96.6}, \textbf{87.7}, \textbf{88.3}) \\
\midrule
\multirow{2}{*}{\makecell{DTD-Syn.}} & \xmark & (98.3, 68.9, 74.6, 95.1) & (96.1, 95.6, 98.7) \\ & \cmark & (\textbf{98.5}, \textbf{69.9}, \textbf{75.4}, \textbf{95.2}) & (\textbf{97.8}, \textbf{96.6}, \textbf{99.2}) \\
\midrule
\multirow{2}{*}{BUSI} & \xmark & (81.5, 45.2, 42.2, 76.2) & (\textbf{87.0}, \textbf{92.5}, \textbf{96.2}) \\ & \cmark
& (\textbf{83.3}, \textbf{45.5}, \textbf{42.6}, \textbf{77.4}) & (85.6, 92.2, 95.4) \\
\midrule
\multirow{2}{*}{ISIC} & \xmark & (88.3, 71.1, 76.2, 80.2) & \multicolumn{1}{c}{--} \\ & \cmark & (\textbf{89.9}, \textbf{73.2}, \textbf{78.1}, \textbf{82.1}) & \multicolumn{1}{c}{--} \\
\midrule
\multirow{2}{*}{OCT17} & \xmark & \multicolumn{1}{c}{--} & (92.4, 91.0, 97.6) \\ & \cmark & \multicolumn{1}{c}{--} & (\textbf{93.9}, \textbf{92.1}, \textbf{98.0}) \\
\midrule
\multirow{2}{*}{HIS} & \xmark & \multicolumn{1}{c}{--} & (62.6, 69.7, \textbf{57.6}) \\ & \cmark & \multicolumn{1}{c}{--} & (62.6, \textbf{69.9}, 57.5) \\
\bottomrule
\end{tabular}
}
\caption{Effect of local and global prototype update in Glocal Refiner.
Metrics: pixel-level (AUROC, $F_1$-max, AP, PRO), and image-level (AUROC, $F_1$-max, AP). 
The symbols \cmark\ and \xmark\ denote enabling and disabling both prototype updates, respectively.
All results are obtained without the Global Voter.}
\label{tab:abl_updates}
\end{table}

\subsection{Analysis}
Unless otherwise stated, all ablations use CLIP ViT-L/14@336px.
We analyze main components, \emph{e.g.}, local and global updates and Glocal Refiner layer selection.
For more qualitative and quantitative analyses, e.g., layer-wise visualizations and Global Voter layer selection, please refer to \textit{Supplementary Material}.

\noindent\textbf{Prototype Update Effects.}
Table~\ref{tab:abl_updates} compares the Glocal Refiner with and without local and global prototype updates.
Enabling the prototype updates improves the Glocal Refiner on most datasets.
On VisA, pixel $F_1$-max and AP decrease slightly, while pixel AUROC, PRO, and all image-level metrics increase. 
The changes on KSDD and BTAD are larger, especially for pixel-level metrics. 
On HIS, AUROC is unchanged and AP marginally decreases by 0.1\%.

\noindent\textbf{Local/Global Updates and Similarity Fusion.}
Table~\ref{tab:abl_glocal_fusion} separates the two prototype updates from the rule used to combine their similarity maps.
Either update improves on the no-update baseline: local-only and global-only variants both raise average image-level AP from 90.7 to 92.4. Using both updates with subtraction gives the highest macro pixel AUROC (96.5\%), PRO (91.4\%), image AUROC (94.2\%), and image AP (92.7\%). Summation gives slightly higher pixel- and image-level $F_1$-max, as well as higher pixel-level AP, but lower AUROC, PRO, and image-level AP. We use subtraction as the default because it gives the strongest balance across pixel- and image-level ranking metrics.

\begin{table*}[!t]
\centering
{%
\fontsize{9pt}{10pt}\selectfont
\setlength{\tabcolsep}{1mm}
\begin{tabular}{lcccccccccc}
\toprule
& \multicolumn{3}{c}{Glocal Refiner} & \multicolumn{4}{c}{Pixel-Level} & \multicolumn{3}{c}{Image-Level} \\
\cmidrule(lr){2-4} \cmidrule(lr){5-8} \cmidrule(lr){9-11}
\multirow{-2.5}{*}{Variant} & Local update & Global update & Fusion & AUROC & $F_1$-max & AP & PRO & AUROC & $F_1$-max & AP \\
\midrule
No update & \xmark & \xmark & $\mathbf{S}_l-\mathbf{S}_g$ & 96.0 & 51.9 & 49.2 & 90.3 & 93.0 & 86.9 & 90.7 \\
Local only & \cmark & \xmark & $\mathbf{S}_l-\mathbf{S}_g$ & 96.1 & 53.2 & 51.1 & 90.6 & 93.8 & 88.2 & 92.4 \\
Global only & \xmark & \cmark & $\mathbf{S}_l-\mathbf{S}_g$ & 96.2 & 53.5 & 51.7 & 90.7 & 93.5 & 88.5 & 92.4 \\
Local + Global (sum) & \cmark & \cmark & $\mathbf{S}_l+\mathbf{S}_g$ & 96.3 & \textbf{53.8} & \textbf{52.5} & 90.9 & 93.6 & \textbf{89.4} & 92.6 \\
\textbf{Glocal Refiner (default)} & \cmark & \cmark & $\mathbf{S}_l-\mathbf{S}_g$ & \textbf{96.5} & 53.2 & 51.3 & \textbf{91.4} & \textbf{94.2} & 89.1 & \textbf{92.7} \\
\bottomrule
\end{tabular}%
}
\caption{Effect of local and global prototype update and similarity fusion on MVTec-AD-to-industrial transfer.
Values are macro averages over VisA, BTAD, KSDD, DAGM, and DTD-Synthetic.}
\label{tab:abl_glocal_fusion}
\end{table*}

\noindent\textbf{Effect of the Global Voter.}
Table~\ref{tab:abl_voter} ablates the Global Voter. The Global Voter improves or preserves image-level performance on the evaluated datasets. Its largest gains occur on VisA and DAGM, while the change is negligible when Glocal Refiner already separates normal and anomalous images well. OCT17 remains unchanged, whereas HIS benefits across all three image-level metrics.

\begin{table}[t]
\centering
{%
\fontsize{9pt}{10pt}\selectfont
\setlength{\tabcolsep}{1mm}
\begin{tabular*}{0.98\columnwidth}{@{\hspace{2pt}\extracolsep{\fill}}lccc@{\hspace{2pt}}}
\toprule
Dataset & AUROC & $F_1$-max & AP\\
\midrule
MVTec-AD & 91.9/\textbf{92.2} & 93.1/\textbf{93.2} & 96.7/\textbf{96.8} \\
VisA & 85.3/\textbf{86.5}  & 82.6/\textbf{83.7} & 88.0/\textbf{89.0} \\
BTAD & 94.2/\textbf{94.3} & 94.1/94.1 & 97.8/97.8 \\
KSDD & 97.2/97.2 & 84.4/84.4 & 90.1/\textbf{90.2} \\
DAGM & 96.6/\textbf{97.7} & 87.7/\textbf{89.9} & 88.3/\textbf{91.1} \\
DTD-Syn. & 97.8/\textbf{98.0} & 96.6/\textbf{97.0} & 99.2/99.2 \\
\midrule
BUSI & 85.6/85.6 & 92.2/92.2 & 95.4/\textbf{95.5} \\
OCT17 & 93.9/93.9 & 92.1/92.1 & 98.0/98.0 \\
HIS & 62.6/\textbf{64.6} & 69.9/\textbf{70.5} & 57.5/\textbf{59.3} \\
\bottomrule
\end{tabular*}}
\caption{Effect of the Global Voter on image-level anomaly classification.
Each cell shows ``without/with'' Global Voter, with all using Glocal Refiner. The horizontal line separates industrial (top) and medical datasets (bottom).
}
\label{tab:abl_voter}
\end{table}

\noindent\textbf{Loss Function.}
Table~\ref{tab:abl_loss} ablates Focal and Dice Losses from Stage~1.
All variants are trained on MVTec-AD and evaluated on VisA.
As shown, removing Dice Loss greatly reduces pixel-level $F_1$-max, AP, and PRO by 24.1\%, 23.1\%, and 24.0\%, respectively, confirming its primary role in localization.
Removing Focal Loss moderately drops pixel-level metrics (by 1.3\%, 1.4\%, and 0.5\%) while slightly improving image-level metrics ($\le$0.3\%). It confirms that Focal Loss well refines localization greatly only at a marginal cost to image-level performance.

\begin{table}[!t]
\centering
\fontsize{9pt}{10pt}\selectfont

\begin{tabular}{@{}
l@{\hspace{3pt}}
c@{\hspace{1.5pt}}
c@{\hspace{1.5pt}}
c@{\hspace{1.5pt}}
c@{\hspace{4pt}}
c@{\hspace{1.5pt}}
c@{\hspace{1.5pt}}
c@{}}
\toprule
\multirow{2.5}{*}{Config}
& \multicolumn{4}{c@{\hspace{4pt}}}{Pixel-Level}
& \multicolumn{3}{c}{Image-Level} \\
\cmidrule(lr){2-5}
\cmidrule(lr){6-8}
& AUROC & $F_1$-max & AP & PRO & AUROC & $F_1$-max & AP \\
\midrule
No Focal & 95.5 & 33.6 & 27.2 & 90.5 & 85.6 & 82.9 & 88.3 \\
No Dice & 86.3 & 10.8 & 5.5 & 67.0 & 78.0 & 80.2 & 79.5 \\
% No Ctr & 95.9 & 34.6 & 28.4 & 91.1 & 85.5 & 82.6 & 88.2 \\No Ctr & 95.9 & 34.6 & 28.4 & 91.1 & 85.5 & 82.6 & 88.2 \\
Full objective & 95.9 & 34.9 & 28.6 & 91.0 & 85.3 & 82.6 & 88.0 \\
\bottomrule
\end{tabular}

\caption{Ablation on Loss function in Stage~1.}
\label{tab:abl_loss}
\end{table}

\begin{figure}[!t]
\centering
\includegraphics[width=\linewidth]{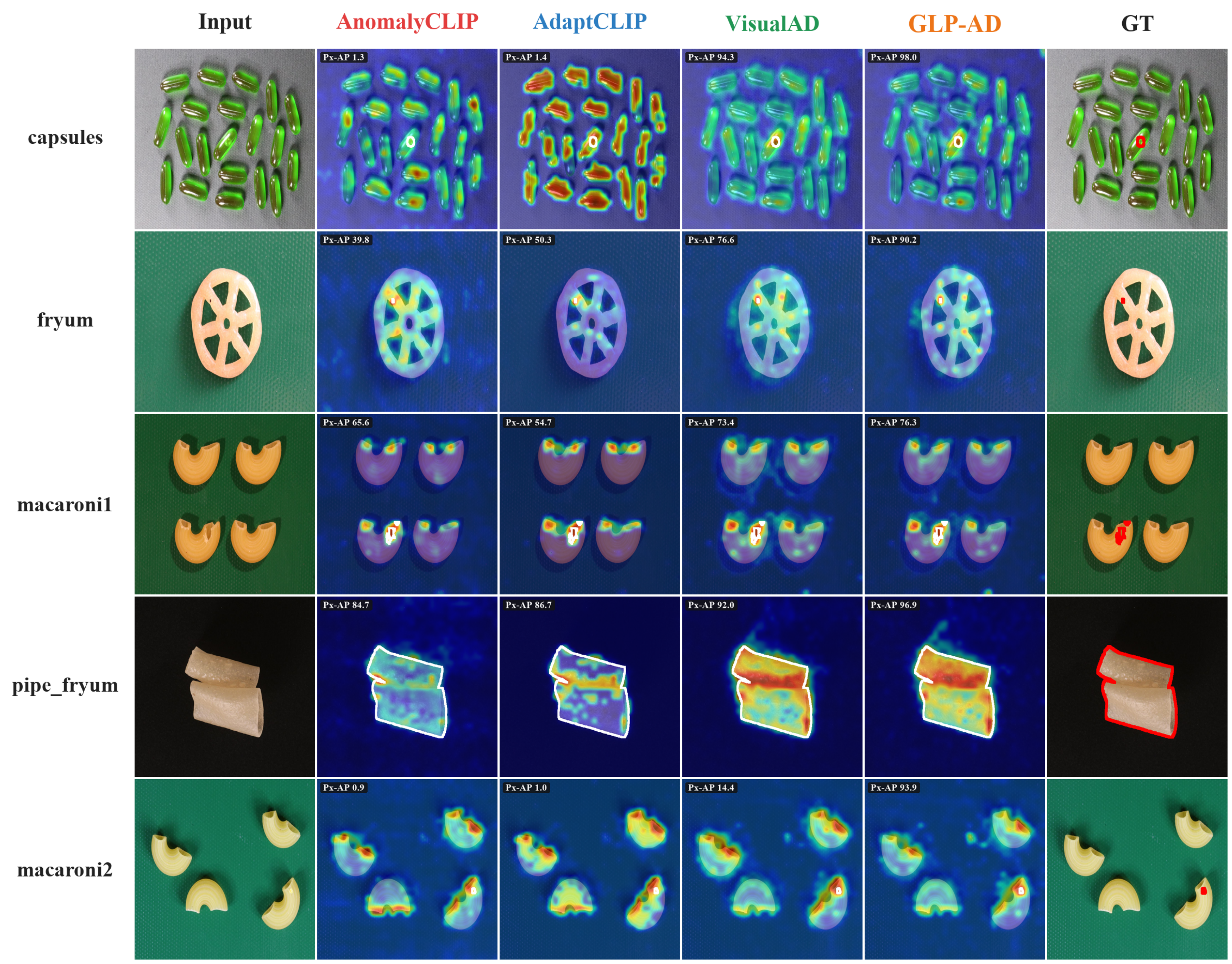}
\caption{Qualitative comparison on VisA.
}
\label{fig:qualitative}
\end{figure}

\noindent\textbf{Effect of Glocal Refiner Layers.}
Table~\ref{tab:abl_refiner_layers} evaluates different layer combinations for the Glocal Refiner under Stage~1.
The full set \(\{6,12,18,24\}\) achieves the best pixel-level AUROC and PRO, as well as all three image-level metrics.
The results also indicate that combining shallow spatial cues with deeper semantic features is more effective than relying on a single layer.
Although \(\{6,12,18\}\) yields slightly higher pixel-level \(F_1\)-max and AP, we select the full set for its stronger overall balance across localization and image-level classification.

\begin{table}[t]
\centering
\fontsize{9pt}{10pt}\selectfont
\setlength{\tabcolsep}{1.7pt}
\begin{tabular}{@{}
l@{\hspace{2pt}}
c@{\hspace{1.5pt}}
c@{\hspace{1.5pt}}
c@{\hspace{1.5pt}}
c@{\hspace{3pt}}
c@{\hspace{1.5pt}}
c@{\hspace{1.5pt}}
c@{}}
\toprule
\multirow{2.5}{*}{Layers}
& \multicolumn{4}{c}{Pixel-Level}
& \multicolumn{3}{c}{Image-Level} \\
\cmidrule(lr){2-5}
\cmidrule(lr){6-8}
& AUROC & \(F_1\)-max & AP & PRO
& AUROC & \(F_1\)-max & AP \\
\midrule
\(\{6\}\)             & 89.2 & 8.1  & 3.9  & 72.9 & 55.5 & 72.8 & 61.9 \\
\(\{12\}\)            & 94.7 & 27.5 & 21.5 & 87.0 & 76.3 & 76.6 & 80.7 \\
\(\{18\}\)            & 95.0 & 28.6 & 22.3 & 87.1 & 83.2 & 80.6 & 86.5 \\
\(\{24\}\)            & 93.4 & 24.8 & 18.4 & 85.9 & 83.8 & 82.5 & 86.3 \\
\(\{6,12\}\)          & 94.0 & 29.4 & 24.0 & 88.0 & 77.8 & 78.2 & 81.9 \\
\(\{6,12,18\}\)       & 95.6 & \textbf{35.1} & \textbf{29.1} & 90.6
                      & 84.0 & 81.3 & 86.8 \\
\(\{6,12,18,24\}\)    & \textbf{95.9} & 34.9 & 28.6 & \textbf{91.0}
                      & \textbf{85.3} & \textbf{82.6} & \textbf{88.0} \\
\bottomrule
\end{tabular}
\caption{Glocal Refiner layer-selection ablation on VisA.}
\label{tab:abl_refiner_layers}
\end{table}

\subsection{Efficiency and Qualitative Analysis}
\noindent\textbf{Efficiency.}
Table~\ref{tab:efficiency} reports total parameters, FLOPs, and throughput over three runs.
GLP-AD uses the fewest parameters and FLOPs and achieves the highest throughput.
Compared with VisualAD, it reduces parameter count by 8.35\% and FLOPs by 5.82\%, while increasing throughput by 5.97\%. 
These results demonstrate GLP-AD's superior efficiency.

\begin{table}[!t]
\centering
{%
\fontsize{9pt}{10pt}\selectfont
\setlength{\tabcolsep}{2pt}
\begin{tabular*}{\columnwidth}
{@{\extracolsep{\fill}}lccc@{}}
\toprule
Method
& \makecell{Total Params\\(M) $\downarrow$}
& \makecell{FLOPs\\(G/image) $\downarrow$}
& \makecell{Throughput\\(images/s) $\uparrow$} \\
\midrule
AnomalyCLIP & 434 & 608 & 8.984 \\
AdaptCLIP-Zero & 429 & 608 & 8.945 \\
VisualAD & 335 & 542 & 12.163 \\
GLP-AD & \textbf{307} & \textbf{511} & \textbf{12.889} \\
\bottomrule
\end{tabular*}
}
\caption{Efficiency comparison with representative ZSAD methods.
% Throughput is reported over three independent runs.
}
\label{tab:efficiency}
\end{table}

\noindent\textbf{Qualitative Analysis.}
Figure~\ref{fig:qualitative} compares GLP-AD with representative ZSAD methods
on the VisA dataset.
As shown, GLP-AD produces more concentrated responses with better ground-truth overlap than existing methods, consistent with the calculated Pixel-level Average Precision (Px-AP) values overlaid on each image. 
% More visualization analyses are provided in the \textit{supplementary material}.

\section{Conclusion}

We presented GLP-AD, a language-free zero-shot anomaly detector that preserves the native token sequence of a frozen visual transformer. 
The Glocal Refiner combines global $\mathtt{CLS}$ context with patch-wise residual evidence for anomaly localization, while Global Voter supplies a complementary image-level prediction from multi-layer $\mathtt{[CLS]}$ tokens.
Extensive experiments on industrial and medical benchmarks have demonstrated its superior ZSAD performance. Our work demonstrates that native tokens from a frozen ViT encoder provide sufficient evidence for ZSAD.
Future work will investigate backbone-independent score calibration and combine multiple ViT encoders to enhance ZSAD performance.

\section*{Acknowledgments}
This work was supported by the National Natural Science Foundation of China (62302188, 62225603).

% \bibliography{references}
\bibliography{aaai2027}

@inproceedings{visualad,
  author    = {Yanning Hou and Peiyuan Li and Zirui Liu and Yitong Wang and Yanran Ruan and Jianfeng Qiu and Ke Xu},
  title     = {{VisualAD}: Language-Free Zero-Shot Anomaly Detection via Vision Transformer},
  booktitle = {CVPR},
  pages     = {21346--21356},
  year      = {2026},
}

@inproceedings{clip,
  author    = {Alec Radford and Jong Wook Kim and Chris Hallacy and Aditya Ramesh and Gabriel Goh and Sandhini Agarwal and Girish Sastry and Amanda Askell and Pamela Mishkin and Jack Clark and Gretchen Krueger and Ilya Sutskever},
  title     = {Learning Transferable Visual Models From Natural Language Supervision},
  booktitle = {ICML},
  pages     = {8748--8763},
  year      = {2021},
}

@inproceedings{padim,
  author    = {Thomas Defard and Aleksandr Setkov and Ang{\'e}lique Loesch and Romaric Audigier},
  title     = {{PaDiM}: A Patch Distribution Modeling Framework for Anomaly Detection and Localization},
  booktitle = {ICPR Workshops},
  pages     = {475--489},
  year      = {2020},
}

@inproceedings{patchcore,
  author    = {Karsten Roth and Latha Pemula and Joaquin Zepeda and Bernhard Sch{\"o}lkopf and Thomas Brox and Peter V. Gehler},
  title     = {Towards Total Recall in Industrial Anomaly Detection},
  booktitle = {CVPR},
  pages     = {14298--14308},
  year      = {2022},
}

@inproceedings{csflow,
  author    = {Marco Rudolph and Tom Wehrbein and Bodo Rosenhahn and Bastian Wandt},
  title     = {Fully Convolutional Cross-Scale-Flows for Image-Based Defect Detection},
  booktitle = {WACV},
  pages     = {1829--1838},
  year      = {2022},
}

@inproceedings{cutpaste,
  author    = {Chun-Liang Li and Kihyuk Sohn and Jinsung Yoon and Tomas Pfister},
  title     = {{CutPaste}: Self-Supervised Learning for Anomaly Detection and Localization},
  booktitle = {CVPR},
  pages     = {9664--9674},
  year      = {2021},
}

@inproceedings{draem,
  author    = {Vitjan Zavrtanik and Matej Kristan and Danijel Sko{\v{c}}aj},
  title     = {{DRAEM} -- A Discriminatively Trained Reconstruction Embedding for Surface Anomaly Detection},
  booktitle = {ICCV},
  pages     = {8310--8319},
  year      = {2021},
}

@inproceedings{memae,
  author    = {Dong Gong and Lingqiao Liu and Vuong Le and Budhaditya Saha and Moussa Reda Mansour and Svetha Venkatesh and Anton van den Hengel},
  title     = {Memorizing Normality to Detect Anomaly: Memory-Augmented Deep Autoencoder for Unsupervised Anomaly Detection},
  booktitle = {ICCV},
  pages     = {1705--1714},
  year      = {2019},
}

@inproceedings{ocgan,
  author    = {Pramuditha Perera and Ramesh Nallapati and Bing Xiang},
  title     = {{OCGAN}: One-Class Novelty Detection Using {GANs} with Constrained Latent Representations},
  booktitle = {CVPR},
  pages     = {2898--2906},
  year      = {2019},
}

@inproceedings{winclip,
  author    = {Jongheon Jeong and Yang Zou and Taewan Kim and Dongqing Zhang and Avinash Ravichandran and Onkar Dabeer},
  title     = {{WinCLIP}: Zero-/Few-Shot Anomaly Classification and Segmentation},
  booktitle = {CVPR},
  pages     = {19606--19616},
  year      = {2023},
}

@inproceedings{anomalyclip,
  author    = {Qihang Zhou and Guansong Pang and Yu Tian and Shibo He and Jiming Chen},
  title     = {{AnomalyCLIP}: Object-agnostic Prompt Learning for Zero-shot Anomaly Detection},
  booktitle = {ICLR},
  year      = {2024},
}

@inproceedings{adaclip,
  author    = {Yunkang Cao and Jiangning Zhang and Luca Frittoli and Yuqi Cheng and Weiming Shen and Giacomo Boracchi},
  title     = {{AdaCLIP}: Adapting {CLIP} with Hybrid Learnable Prompts for Zero-Shot Anomaly Detection},
  booktitle = {ECCV},
  pages     = {55--72},
  year      = {2024},
}

@inproceedings{bayespfl,
  author    = {Zhen Qu and Xian Tao and Xinyi Gong and Shichen Qu and Qiyu Chen and Zhengtao Zhang and Xingang Wang and Guiguang Ding},
  title     = {Bayesian Prompt Flow Learning for Zero-Shot Anomaly Detection},
  booktitle = {CVPR},
  pages     = {30398--30408},
  year      = {2025},
}

@inproceedings{aaclip,
  author    = {Wenxin Ma and Xu Zhang and Qingsong Yao and Fenghe Tang and Chenxu Wu and Yingtai Li and Rui Yan and Zihang Jiang and S. Kevin Zhou},
  title     = {{AA-CLIP}: Enhancing Zero-Shot Anomaly Detection via Anomaly-Aware {CLIP}},
  booktitle = {CVPR},
  pages     = {4744--4754},
  year      = {2025},
}

@inproceedings{adaptclip,
  author    = {Bin-Bin Gao and Yue Zhou and Jiangtao Yan and Yuezhi Cai and Weixi Zhang and Meng Wang and Jun Liu and Yong Liu and Lei Wang and Chengjie Wang},
  title     = {{AdaptCLIP}: Adapting {CLIP} for Universal Visual Anomaly Detection},
  booktitle = {AAAI},
  pages     = {4095--4103},
  year      = {2026},
}

@inproceedings{focalloss,
  author    = {Tsung-Yi Lin and Priya Goyal and Ross Girshick and Kaiming He and Piotr Doll{\'a}r},
  title     = {Focal Loss for Dense Object Detection},
  booktitle = {ICCV},
  pages     = {2980--2988},
  year      = {2017},
}

@inproceedings{diceloss,
  author    = {Fausto Milletari and Nassir Navab and Seyed-Ahmad Ahmadi},
  title     = {{V-Net}: Fully Convolutional Neural Networks for Volumetric Medical Image Segmentation},
  booktitle = {3DV},
  pages     = {565--571},
  year      = {2016},
}

@inproceedings{mvtec,
  author    = {Paul Bergmann and Michael Fauser and David Sattlegger and Carsten Steger},
  title     = {{MVTec} {AD} -- A Comprehensive Real-World Dataset for Unsupervised Anomaly Detection},
  booktitle = {CVPR},
  pages     = {9592--9600},
  year      = {2019},
}

@inproceedings{visa,
  author    = {Yang Zou and Jongheon Jeong and Latha Pemula and Dongqing Zhang and Onkar Dabeer},
  title     = {{SPot}-the-Difference Self-supervised Pre-training for Anomaly Detection and Segmentation},
  booktitle = {ECCV},
  pages     = {392--408},
  year      = {2022},
}

@inproceedings{btad,
  author    = {Pankaj Mishra and Riccardo Verk and Daniele Fornasier and Claudio Piciarelli and Gian Luca Foresti},
  title     = {{VT-ADL}: A Vision Transformer Network for Image Anomaly Detection and Localization},
  booktitle = {ISIE},
  pages     = {1--6},
  year      = {2021},
}

@article{ksdd,
  author    = {Domen Tabernik and Samo {\v{S}}ela and Jure Skvar{\v{c}} and Danijel Sko{\v{c}}aj},
  title     = {Segmentation-Based Deep-Learning Approach for Surface-Defect Detection},
  journal   = {Journal of Intelligent Manufacturing},
  pages     = {759--776},
  year      = {2020},
}

@misc{dagm,
  author = {Matthias Wieler and Tobias Hahn and Fred A. Hamprecht},
  title  = {Weakly Supervised Learning for Industrial Optical Inspection},
  year   = {2007},
}

@inproceedings{dtc,
  author    = {Toshimichi Aota and Lloyd Teh Tzer Tong and Takayuki Okatani},
  title     = {Zero-shot versus Many-shot: Unsupervised Texture Anomaly Detection},
  booktitle = {WACV},
  pages     = {5564--5572},
  year      = {2023},
}

@article{aprilgan,
  author  = {Xuhai Chen and Yue Han and Jiangning Zhang},
  title   = {A Zero-/Few-Shot Anomaly Classification and Segmentation Method for {CVPR} 2023 {VAND} Workshop Challenge Tracks 1\&2: 1st Place on Zero-Shot {AD} and 4th Place on Few-Shot {AD}},
  journal = {CoRR},
  volume  = {abs/2305.17382},
  year    = {2023},
}

@article{clipad,
  author    = {Xuhai Chen and Jiangning Zhang and Guanzhong Tian and Haoyang He and Wuhao Zhang and Yabiao Wang and Chengjie Wang and Yunsheng Wu and Yong Liu},
  title     = {{CLIP-AD}: A Language-Guided Staged Dual-Path Model for Zero-Shot Anomaly Detection},
  journal   = {CoRR},
  volume    = {abs/2311.00453},
  year      = {2023},
}

@article{dinov2,
  author  = {Maxime Oquab and Timoth{\'e}e Darcet and Th{\'e}o Moutakanni
             and Huy Vo and Marc Szafraniec and Vasil Khalidov
             and Pierre Fernandez and Daniel Haziza and Francisco Massa
             and Alaaeldin El-Nouby and Mahmoud Assran and Nicolas Ballas
             and Wojciech Galuba and Russell Howes and Po-Yao Huang
             and Shang-Wen Li and Ishan Misra and Michael Rabbat
             and Vasu Sharma and Gabriel Synnaeve and Hu Xu
             and Herv{\'e} J{\'e}gou and Julien Mairal and Patrick Labatut
             and Armand Joulin and Piotr Bojanowski},
  title   = {{DINOv2}: Learning Robust Visual Features without Supervision},
  journal = {Transactions on Machine Learning Research},
  year    = {2024},
}

@inproceedings{radio,
  author    = {Mike Ranzinger and Greg Heinrich and Jan Kautz and Pavlo Molchanov},
  title     = {{AM-RADIO}: Agglomerative Vision Foundation Model Reduce All Domains Into One},
  booktitle = {CVPR},
  pages     = {12490--12500},
  year      = {2024},
}

@article{busi,
  title={Dataset of Breast Ultrasound Images},
  author={Al-Dhabyani, Walid and Gomaa, Mohammed and Khaled, Hussien and Fahmy, Aly},
  journal={Data in Brief},
  volume={28},
  pages={104863},
  year={2020},
}

@article{oct17,
  title={Identifying Medical Diagnoses and Treatable Diseases by Image-Based Deep Learning},
  author={Kermany, Daniel S. and Goldbaum, Michael and Cai, Wenjia and others},
  journal={Cell},
  pages={1122--1131.e9},
  year={2018},
}

@article{his,
  title={Diagnostic Assessment of Deep Learning Algorithms for Detection of Lymph Node Metastases in Women With Breast Cancer},
  author={Ehteshami Bejnordi, Babak and Veta, Mitko and van Diest, Paul Johannes and van Ginneken, Bram and Karssemeijer, Nico and Litjens, Geert and van der Laak, Jeroen A. W. M. and the CAMELYON16 Consortium},
  journal={JAMA},
  pages={2199--2210},
  year={2017},
}

@article{isic,
  title   = {Skin Lesion Analysis toward Melanoma Detection: A Challenge
             at the International Symposium on Biomedical Imaging ({ISBI})
             2016, Hosted by the International Skin Imaging Collaboration
             ({ISIC})},
  author  = {Gutman, David and Codella, Noel C. F. and Celebi, M. Emre
             and Helba, Brian and Marchetti, Michael A. and Mishra, Nabin
             and Halpern, Allan},
  journal = {CoRR},
  volume  = {abs/1605.01397},
  year    = {2016},
}

@inproceedings{anomalymoe,
  title={{AnomalyMoE}: Towards a language-free generalist model for unified visual anomaly detection},
  author={Gu, Zhaopeng and Zhu, Bingke and Zhu, Guibo and Chen, Yingying and Ge, Wei and Tang, Ming and Wang, Jinqiao},
  booktitle={AAAI},
  pages={4348--4356},
  year={2026}
}

@inproceedings{tps,
  title={Aligning and prompting anything for zero-shot generalized anomaly detection},
  author={Ma, Jitao and Xie, Weiying and Ye, Hangyu and Li, Daixun and Fang, Leyuan},
  booktitle={AAAI},
  pages={5964--5972},
  year={2025}
}

@inproceedings{dzad,
  title={{DZAD}: Diffusion-based Zero-shot anomaly detection},
  author={Zhang, Tianrui and Gao, Liang and Li, Xinyu and Gao, Yiping},
  booktitle={AAAI},
  pages={10131--10138},
  year={2025}
}

@inproceedings{anomalygpt,
  title={{AnomalyGPT}: Detecting industrial anomalies using large vision-language models},
  author={Gu, Zhaopeng and Zhu, Bingke and Zhu, Guibo and Chen, Yingying and Tang, Ming and Wang, Jinqiao},
  booktitle={AAAI},
  pages={1932--1940},
  year={2024}
}

@inproceedings{mmrd,
  title={Rethinking reverse distillation for multi-modal anomaly detection},
  author={Gu, Zhihao and Zhang, Jiangning and Liu, Liang and Chen, Xu and Peng, Jinlong and Gan, Zhenye and Jiang, Guannan and Shu, Annan and Wang, Yabiao and Ma, Lizhuang},
  booktitle={AAAI},
  pages={8445--8453},
  year={2024}
}

@inproceedings{cpkd,
  title={Co-progression knowledge distillation with knowledge prototype for industrial anomaly detection},
  author={Yang, Bokang and Zhang, Zhe and Ma, Jie},
  booktitle={AAAI},
  pages={13008--13016},
  year={2025}
}

@inproceedings{anomalyvfm,
  author    = {Matic Fu{\v{c}}ka and Vitjan Zavrtanik and Danijel Sko{\v{c}}aj},
  title     = {{AnomalyVFM} -- Transforming Vision Foundation Models into
               Zero-Shot Anomaly Detectors},
  booktitle = {CVPR},
  pages     = {35555--35566},
  year      = {2026},
}

@inproceedings{hypad,
  author    = {Huimin Li and Zhentao Chen and Yunhao Xu and Junlin Hu},
  title     = {Hyperbolic Anomaly Detection},
  booktitle = {CVPR},
  pages     = {17511--17520},
  year      = {2024},
}

@inproceedings{segad,
  author    = {Aimira Baitieva and David Hurych and Victor Besnier and Olivier Bernard},
  title     = {Supervised Anomaly Detection for Complex Industrial Images},
  booktitle = {CVPR},
  pages     = {17754--17762},
  year      = {2024},
}

@inproceedings{realiad,
  author    = {Chengjie Wang and Wenbing Zhu and Bin-Bin Gao and Zhenye Gan and Jiangning Zhang and Zhihao Gu and Shuguang Qian and Mingang Chen and Lizhuang Ma},
  title     = {{Real-IAD}: A Real-World Multi-View Dataset for Benchmarking Versatile Industrial Anomaly Detection},
  booktitle = {CVPR},
  pages     = {22883--22892},
  year      = {2024},
}

@inproceedings{anomalyov,
  author    = {Jiacong Xu and Shao-Yuan Lo and Bardia Safaei and Vishal M. Patel and Isht Dwivedi},
  title     = {Towards Zero-Shot Anomaly Detection and Reasoning with Multimodal Large Language Models},
  booktitle = {CVPR},
  pages     = {20370--20382},
  year      = {2025},
}

@inproceedings{dlvpclip,
  author    = {Gaowei Zhang and Lihe Zhang},
  title     = {{DLVP-CLIP}: Enhancing Fine-Grained Zero-Shot Anomaly Detection via Dynamic Local Visual Prompting},
  booktitle = {CVPR},
  pages     = {35524--35533},
  year      = {2026},
}

@inproceedings{moeclip,
  author    = {Jun Yeong Park and JunYoung Seo and Minji Kang and Yu Rang Park},
  title     = {{MoECLIP}: Patch-Specialized Experts for Zero-Shot Anomaly Detection},
  booktitle = {CVPR},
  pages     = {35534--35544},
  year      = {2026},
}

@inproceedings{rempad,
  author    = {Hongchi Ma and Guanglei Yang and Debin Zhao and Yanli Ji and Wangmeng Zuo},
  title     = {{ReMP-AD}: Retrieval-Enhanced Multi-Modal Prompt Fusion for Few-Shot Industrial Visual Anomaly Detection},
  booktitle = {ICCV},
  pages     = {20425--20434},
  year      = {2025},
}

@inproceedings{rareclip,
  author    = {Jianfang He and Min Cao and Silong Peng and Qiong Xie},
  title     = {{RareCLIP}: Rarity-Aware Online Zero-Shot Industrial Anomaly Detection},
  booktitle = {ICCV},
  pages     = {24478--24487},
  year      = {2025},
}

@inproceedings{feclip,
  author    = {Tao Gong and Qi Chu and Bin Liu and Wei Zhou and Nenghai Yu},
  title     = {{FE-CLIP}: Frequency Enhanced {CLIP} Model for Zero-Shot Anomaly Detection and Segmentation},
  booktitle = {ICCV},
  pages     = {21220--21230},
  year      = {2025},
}

@inproceedings{multiads,
  author    = {Ylli Sadikaj and Hongkuan Zhou and Lavdim Halilaj and Stefan Schmid and Steffen Staab and Claudia Plant},
  title     = {{MultiADS}: Defect-Aware Supervision for Multi-Type Anomaly Detection and Segmentation in Zero-Shot Learning},
  booktitle = {ICCV},
  pages     = {22978--22988},
  year      = {2025},
}

@inproceedings{glass,
  author    = {Qiyu Chen and Huiyuan Luo and Chengkan Lv and Zhengtao Zhang},
  title     = {A Unified Anomaly Synthesis Strategy with Gradient Ascent for Industrial Anomaly Detection and Localization},
  booktitle = {ECCV},
  pages     = {37--54},
  year      = {2024},
}

@inproceedings{threecad,
  author    = {Enquan Yang and Peng Xing and Hanyang Sun and Wenbo Guo and Yuanwei Ma and Zechao Li and Dan Zeng},
  title     = {{3CAD}: A Large-Scale Real-World {3C} Product Dataset for Unsupervised Anomaly Detection},
  booktitle = {AAAI},
  pages     = {9175--9183},
  year      = {2025},
}

@inproceedings{iadr1,
  author    = {Yanhui Li and Yunkang Cao and Chengliang Liu and Yuan Xiong and Xinghui Dong and Chao Huang},
  title     = {{IAD-R1}: Reinforcing Consistent Reasoning in Industrial Anomaly Detection},
  booktitle = {AAAI},
  pages     = {6583--6591},
  year      = {2026},
}

@inproceedings{promptmoe,
  author    = {Yuheng Shao and Lizhang Wang and Changhao Li and Peixian Chen and Qinyuan Liu},
  title     = {{PromptMoE}: Generalizable Zero-Shot Anomaly Detection via Visually-Guided Prompt Mixtures},
  booktitle = {AAAI},
  pages     = {8878--8886},
  year      = {2026},
}

@inproceedings{hipl,
  author    = {Shun Wei and Jielin Jiang and Xiaolong Xu},
  title     = {Exploring High-order-aware Prompt Learning for Zero-shot Anomaly Detection},
  booktitle = {AAAI},
  pages     = {10566--10574},
  year      = {2026},
}

\clearpage
\section*{Supplementary Material}

\setcounter{section}{0}
\setcounter{figure}{0}
\setcounter{table}{0}
\renewcommand{\thesection}{S\arabic{section}}
\renewcommand{\thesubsection}{\thesection.\arabic{subsection}}
\renewcommand{\thefigure}{S\arabic{figure}}
\renewcommand{\thetable}{S\arabic{table}}

\providecommand{\R}[1]{\textbf{#1}}
\providecommand{\B}[1]{\underline{#1}}
\providecommand{\tl}[1]{#1}

This supplementary material provides additional implementation and reproducibility details (Section~\ref{sec:supp-implementation}), extended comparisons and a backbone ablation (Section~\ref{sec:supp-comparison}), and additional component ablations (Section~\ref{sec:supp-ablation}).
It further reports training dynamics and computational statistics (Section~\ref{sec:supp-efficiency}), mechanism analysis (Section~\ref{sec:supp-mechanism}), and limitations (Section~\ref{sec:supp-limitations}).

\section{More Implementation Details}
\label{sec:supp-implementation}

\subsection{Model and Preprocessing}

\noindent\textbf{CLIP backbone and input preprocessing.}
The primary GLP-AD configuration uses a frozen CLIP~\cite{clip} ViT-L/14@336px visual encoder.
Input images are bicubically resized and center-cropped to \(518\times518\), followed by normalization with the standard CLIP mean and standard deviation. No stochastic data augmentation is applied during training or evaluation.
Because the input resolution differs from the nominal resolution of the CLIP visual backbone, its visual positional embeddings are bicubically interpolated to match the resulting patch-token grid before being added to the visual tokens.

\subsection{Architecture Details}

\noindent\textbf{Glocal Refiner.}
The Glocal Refiner extracts native patch and \(\mathtt{[CLS]}\) tokens from layers $\mathcal{L}=\{6,12,18,24\}$.
At each selected layer, the shared projection MLP has dimensions \(1024\rightarrow512\rightarrow256\rightarrow128\), with GELU activations and dropout 0.1. The projected feature dimension and prototype dimension are both \(D=128\).

Each selected layer maintains independently initialized global and local base prototypes,
\(\mathbf{p}_{g}^{(\ell)},\mathbf{p}_{l}^{(\ell)}\in\mathbb{R}^{D}\).
They are initialized as
\(\mathbf{p}_{g}^{(\ell)},\mathbf{p}_{l}^{(\ell)}
\sim
\mathcal{N}
\left(
    \mathbf{0},
    \frac{0.01}{D}\mathbf{I}_{D}
\right).\)

\noindent\textbf{Global Voter.}
The Global Voter extracts native \(\mathtt{[CLS]}\) tokens from layers
\(\mathcal{G}=\{12,15,18,21,24\}\).
Each selected representation is projected to 128 dimensions before being compared with the corresponding normal and abnormal class prototypes.
The main paper reports the primary Glocal Refiner layer-selection study.
Section~\ref{sec:supp-ablation} provides the complete Global Voter layer-selection study.

\subsection{Optimization Details}

\noindent\textbf{Common settings.}
Both stages use AdamW with a batch size of 8 and
\(\boldsymbol{\beta}=(0.9,0.999)\).
The main parameter groups use a weight decay of 0.01, whereas prototype-update
and layer-aggregation parameter groups do not use weight decay. The loss terms in Stage 1 are equally weighted, with each term assigned a weight of 1.

\noindent\textbf{Stage 1 with MVTec-AD as the source dataset.}
Stage~1 trains the Glocal Refiner for three epochs. The base learning rate is \(6\times10^{-5}\) and follows cosine annealing, decaying to 10\% of its initial value by the end of Stage~1. The prototype-update learning rates over the three epochs are
\(\{8\times10^{-5},\,8\times10^{-4},\,3\times10^{-4}\}\).
The Glocal Refiner layer-aggregation weights are frozen during the first epoch and optimized with learning rates \(\{4.5\times10^{-3},\,2\times10^{-4}\}\) in epochs 2 and 3, respectively. The global and local update scales are both initialized to 0.08.

\noindent\textbf{Stage 1 with VisA as the source dataset.}
Stage~1 trains the Glocal Refiner for two epochs with a base learning rate of
\(7.8\times10^{-5}\). The prototype-update learning rates are
\(\{1.2\times10^{-4},\,1\times10^{-5}\}\).
The layer-aggregation weights are frozen during the first epoch and optimized with a learning rate of \(4.5\times10^{-3}\) in the second epoch. The global and local update scales are initialized to 0.04 and 0.06, respectively.

\noindent\textbf{Stage 2: Global Voter.}
Stage~2 freezes the visual encoder and all Stage~1 Glocal Refiner parameters, and trains only the Global Voter for three epochs with a batch size of 8. 
The learning-rate schedules for its main parameters are
\(\{5\times10^{-3},\,5\times10^{-4},\,4\times10^{-5}\}\)
for MVTec-AD source training and
\(\{2\times10^{-4},\,2\times10^{-4},\,2\times10^{-5}\}\)
for VisA source training. For both source datasets, the Global Voter layer-aggregation weights are frozen during the first epoch and optimized with learning rates
\(\{1\times10^{-3},\,1\times10^{-4}\}\) in epochs 2 and 3, respectively.

\subsection{Backbone Transfer and Evaluation Protocol}

\noindent\textbf{Backbone Transfer.}
For the backbone-transfer experiments, the frozen CLIP visual encoder is replaced by a frozen DINOv2~\cite{dinov2} ViT-L/14 or RADIOv2.5-L~\cite{radio}.
DINOv2 inputs are resized to \(518\times518\) and normalized with the standard DINOv2 statistics. RADIO inputs are bicubically resized and center-cropped to \(768\times768\); RADIO performs normalization internally and converts grayscale images to RGB.
Both variants retain the selected layers, Glocal Refiner and Global Voter structures, loss functions, learning-rate schedules, prototype-update settings, layer-aggregation settings, and final score-fusion coefficient of the CLIP configuration.

\noindent\textbf{Stage-specific predictions.}
Pixel-level results are produced by the Stage~1 Glocal Refiner. Image-level results are obtained after Stage~2 by equally combining the map-derived and Global Voter probabilities:
\(s
=
0.5\,p_{\mathrm{gr}}
+
0.5\,p_{\mathrm{gv}}.\)

\noindent\textbf{Source-checkpoint assignment.}
All three variants follow the checkpoint assignment described in the main paper.
No target-domain gradient update, fine-tuning, or target-specific checkpoint selection is performed.

\noindent\textbf{Medical class definitions and splits.}
As in methods such as VisualAD, the normal class is ``normal'', while the abnormal classes are BUSI (benign + malignant), OCT17 (CNV, DME, DRUSEN), HIS (tumor), and ISIC (abnormal).
All datasets use public test splits without patient-level separation. Table~\ref{tab:dataset-splits} summarizes the evaluation-split statistics of the ten industrial and medical benchmarks.

\begin{table*}[t]
\centering
\small
\setlength{\tabcolsep}{3pt}
\begin{tabular}{lrlrrrl}
\toprule
Dataset & Classes & \makecell{Imaging\\Modality} & Normal & Anomaly & Total & \makecell{Application\\Domain} \\
\midrule
\multicolumn{7}{l}{\textit{Industrial}} \\
MVTec-AD           & 15 & Photography  &  467 & 1258 & 1725 & Defect detection \\
VisA               & 12 & Photography  &  962 & 1200 & 2162 & Defect detection \\
BTAD               &  3 & Photography  &  451 &  290 &  741 & Defect detection \\
KSDD               &  1 & Photography  &  286 &   54 &  340 & Defect detection \\
DTD-Synthetic      & 12 & Photography  &  357 &  947 & 1304 & Defect detection \\
DAGM               & 10 & Photography  & 6996 & 1054 & 8050 & Defect detection \\
\midrule
\multicolumn{7}{l}{\textit{Medical}} \\
HIS    &  1 & Histopathology & 1003 & 994 & 1997 & Histopathology \\
OCT17  &  1 & OCT           &  242 & 726 &  968 & Retinal \\
BUSI   &  1 & Ultrasound    &  133 & 647 &  780 & Breast \\
ISIC   &  1 & Dermoscopy    &    0 & 379 &  379 & Skin lesion \\
\bottomrule
\end{tabular}
\caption{Test-split statistics of the ten benchmarks. All sample counts refer to the test split only.}
\label{tab:dataset-splits}
\end{table*}

\noindent\textbf{KSDD evaluation split.}
For KSDD, the main comparison follows the verified 340-image test split used to report the published baseline results.

\noindent\textbf{Metric implementation.}
Image-level and pixel-level AUROC, \(F_1\)-max, and AP are computed over the complete evaluation split. 
Pixel-level PRO follows the evaluation range and thresholding protocol used for the corresponding baseline comparison.
Image-level metrics are omitted for ISIC because the evaluated split contains only anomalous images.

\subsection{Computing Environment, Randomness, and Runtime Measurements}

\noindent\textbf{Main experimental environment.}
The main GLP-AD training, ablation, and target-domain evaluation experiments
are conducted on a single NVIDIA GeForce RTX 4090 GPU with 24\,GB of memory
and 25 vCPUs on an Intel Xeon Platinum 8481C processor. The software
environment consists of Ubuntu 22.04, Python 3.10, PyTorch 2.1.2, and
CUDA 11.8.

\noindent\textbf{Randomness and Runtime Measurements.}
GLP-AD training uses a fixed random seed of 111, whereas evaluation uses a fixed seed of 42. 
Unless otherwise stated, the main performance and ablation results use these predefined seeds.
The controlled runtime measurements are independently repeated three times and reported as mean \(\pm\) standard deviation.
The controlled inference-efficiency benchmark is conducted separately on a
single NVIDIA GeForce RTX 3090 GPU. The full protocol is described in
Section~\ref{sec:supp-efficiency}.

\section{Extended Comparison with Existing Methods}
\label{sec:supp-comparison}

For CLIP-based baselines, we report ViT-L/14@336px results when available; WinCLIP is reported with ViT-B/16@240px, following the configuration used in the cited source~\cite{winclip}.
Because the methods differ in source-training data, optimization settings, and checkpoint-selection procedures, Table~\ref{tab:supp-compact-comparison} compares methods under their reported protocols rather than under a controlled reimplementation.

\begin{table*}[!t]
\centering
\fontsize{9pt}{10pt}\selectfont
\setlength{\tabcolsep}{2.0pt}

\begin{tabular*}{\textwidth}{@{\extracolsep{\fill}}cclcccc@{}}
\toprule
Domain & Level & Dataset
& \makecell{WinCLIP}
& \makecell{APRIL-GAN}
& \makecell{CLIP-AD}
& \makecell{GLP-AD (CLIP)} \\
\midrule

\multirow{12}{*}{Industrial}
& \multirow{6}{*}{Image}
& MVTec-AD
& (\B{87.1},\B{90.7},\B{94.2})
& (\tl{86.1},\tl{90.4},\tl{93.6})
& (\tl{74.1},\tl{86.3},\tl{88.1})
& (\R{92.2},\R{93.2},\R{96.8}) \\
& & VisA
& (\tl{71.5},\tl{76.6},\tl{75.0})
& (\B{77.4},\B{78.6},\B{80.9})
& (\tl{66.2},\tl{74.3},\tl{71.4})
& (\R{86.5},\R{83.7},\R{89.0}) \\
& & BTAD
& (\tl{66.5},\tl{67.3},\tl{67.0})
& (\B{73.7},\B{68.7},\B{69.9})
& (\tl{66.7},\tl{65.9},\tl{67.3})
& (\R{94.3},\R{94.1},\R{97.8}) \\
& & KSDD
& (\tl{93.2},\tl{78.8},\tl{86.0})
& (\tl{96.6},\B{85.0},\B{91.2})
& (\R{97.4},\R{87.3},\R{92.5})
& (\B{97.2},84.4,90.2) \\
& & DAGM
& (\tl{89.6},\tl{70.8},\tl{74.8})
& (\B{94.4},\B{80.3},\B{83.9})
& (\tl{62.1},\tl{37.1},\tl{32.3})
& (\R{97.7},\R{89.9},\R{91.1}) \\
& & DTD-Syn.
& (\B{85.9},\B{89.2},\tl{93.8})
& (\tl{85.5},\tl{89.1},\B{94.0})
& (\tl{75.1},\tl{86.3},\tl{88.0})
& (\R{98.0},\R{97.0},\R{99.2}) \\

\cmidrule(l{-1pt}r{-1pt}){3-7}

& \multirow{6}{*}{Pixel}
& MVTec-AD
& (\tl{67.6},\tl{12.7},\tl{7.0},\tl{32.3})
& (\B{87.5},\B{42.3},\B{39.1},\tl{43.7})
& (\tl{77.9},\tl{26.3},\tl{21.1},\B{55.7})
& (\R{90.8},\R{44.3},\R{43.0},\R{87.5}) \\
& & VisA
& (\tl{67.1},\tl{5.6},\tl{2.7},\tl{37.9})
& (\B{93.8},\B{32.6},\B{26.2},\B{86.5})
& (\tl{93.0},\tl{24.1},\tl{17.9},\tl{80.2})
& (\R{95.9},\R{34.9},\R{28.6},\R{91.0}) \\
& & BTAD
& (\tl{74.2},\tl{16.1},\tl{10.5},\tl{24.8})
& (\B{91.3},\B{40.1},\B{37.7},\tl{21.0})
& (\tl{80.9},\tl{24.1},\tl{18.3},\B{41.4})
& (\R{93.7},\R{50.8},\R{45.3},\R{82.2}) \\
& & KSDD
& (\tl{89.5},\tl{4.2},\tl{1.8},\tl{67.1})
& (\tl{93.9},\tl{43.9},\tl{35.9},\tl{84.9})
& (\B{97.5},\B{45.5},\B{39.4},\B{87.7})
& (\R{98.7},\R{52.4},\R{49.2},\R{96.6}) \\
& & DAGM
& (\B{88.5},\tl{5.7},\tl{2.8},\B{66.0})
& (\tl{84.4},\B{35.1},\B{27.8},\tl{12.7})
& (\tl{69.1},\tl{20.9},\tl{14.7},\tl{36.1})
& (\R{95.8},\R{58.1},\R{58.0},\R{91.9}) \\
& & DTD-Syn.
& (\tl{65.9},\tl{5.9},\tl{3.0},\tl{25.9})
& (\B{94.9},\B{60.4},\B{61.0},\tl{33.8})
& (\tl{86.6},\tl{35.8},\tl{31.0},\B{63.2})
& (\R{98.5},\R{69.9},\R{75.4},\R{95.2}) \\

\midrule

\multirow{5}{*}{Medical}
& \multirow{3}{*}{Image}
& BUSI
& (\B{79.1},\B{91.0},\B{94.5})
& (\tl{73.3},\tl{90.7},\tl{92.9})
& (\tl{72.8},\tl{90.7},\tl{93.1})
& (\R{85.6},\R{92.2},\R{95.5}) \\
& & OCT17
& (\B{59.3},\B{85.7},\tl{82.5})
& (\tl{30.4},\tl{81.7},\tl{67.0})
& (\tl{58.1},\tl{83.6},\B{84.1})
& (\R{93.9},\R{92.1},\R{98.0}) \\
& & HIS
& (\R{72.9},\R{73.0},\R{66.5})
& (\tl{59.8},\tl{67.5},\tl{56.5})
& (\tl{44.7},\tl{66.6},\tl{46.0})
& (\B{64.6},\B{70.5},\B{59.3}) \\

\cmidrule(l{-1pt}r{-1pt}){3-7}

& \multirow{2}{*}{Pixel}
& BUSI
& (\tl{59.3},\tl{17.2},\tl{10.1},\tl{19.0})
& (\B{81.7},\B{41.1},\B{37.4},\B{73.1})
& (\tl{64.6},\tl{22.7},\tl{17.5},\tl{51.0})
& (\R{83.3},\R{45.5},\R{42.6},\R{77.4}) \\
& & ISIC
& (\tl{53.6},\tl{45.4},\tl{29.5},\tl{16.1})
& (\R{90.2},\B{72.3},\R{79.8},\B{77.9})
& (\tl{79.8},\tl{60.1},\tl{62.1},\tl{62.8})
& (\B{89.9},\R{73.2},\B{78.1},\R{82.1}) \\
\bottomrule
\end{tabular*}

\caption{Extended comparison with WinCLIP and the closest adapter-based baselines.
WinCLIP uses CLIP ViT-B/16@240px; APRIL-GAN, CLIP-AD, and GLP-AD use CLIP ViT-L/14@336px.
Image-level results are reported as (AUROC, \(F_1\)-max, AP), and pixel-level
results as (AUROC, \(F_1\)-max, AP, PRO).
Bold and \underline{underline} indicate the best and second-best results within this four-method comparison, respectively.}
\label{tab:supp-compact-comparison}
\end{table*}

In Table~\ref{tab:supp-compact-comparison}, GLP-AD achieves the best image-level results on seven of the nine evaluated datasets; CLIP-AD leads all three image-level metrics on KSDD, whereas WinCLIP leads them on HIS.
At the pixel level, GLP-AD leads all four metrics on seven of the eight datasets. On ISIC, APRIL-GAN obtains the highest AUROC and AP, whereas GLP-AD achieves the highest \(F_1\)-max and PRO.

\subsection{Backbone Ablation}

All three variants use the same GLP-AD modules, optimization schedules, selected layers, layer-aggregation settings, and source-checkpoint assignment; only the frozen visual backbone and its required input resolution differ.
Replacing CLIP with DINOv2 increases the macro-averaged industrial pixel-level AUROC, \(F_1\)-max, AP, and PRO from \((95.6,51.7,49.9,90.7)\) to \((95.8,52.9,52.5,91.5)\).
Conversely, the CLIP variant achieves higher image-level macro averages.
Replacing CLIP with RADIO further increases the macro-averaged industrial pixel-level AUROC, \(F_1\)-max, and AP from \((95.6,51.7,49.9)\) to \((96.3,54.5,52.9)\), whereas PRO decreases from 90.7 to 89.9.
Its image-level macro averages remain below CLIP.

\begin{table*}[!t]
\centering
\fontsize{9pt}{10pt}\selectfont
\setlength{\tabcolsep}{2.0pt}
\begin{tabular*}{\textwidth}{@{\extracolsep{\fill}}cclccc@{}}
\toprule
Domain & Level & Dataset & CLIP & DINOv2 & RADIO \\
\midrule
\multicolumn{3}{c}{Backbone} & ViT-L/14@336px & ViT-L/14 & RADIOv2.5-L \\
\midrule
\multirow{12}{*}{Industrial}
& \multirow{6}{*}{Image}
& MVTec-AD & (\B{92.2},\B{93.2},\R{96.8}) & (\tl{87.0},\tl{90.8},\tl{92.6}) & (\R{92.4},\R{93.3},\R{96.8}) \\
& & VisA & (\B{86.5},\tl{83.7},\B{89.0}) & (\tl{84.8},\B{83.9},\tl{87.3}) & (\R{89.3},\R{85.7},\R{92.0}) \\
& & BTAD & (\R{94.3},\R{94.1},\R{97.8}) & (\B{93.4},\tl{88.5},\tl{93.1}) & (\tl{88.2},\B{91.0},\B{95.6}) \\
& & KSDD & (\B{97.2},\B{84.4},\R{90.2}) & (\R{97.7},\R{87.2},\B{90.1}) & (\tl{89.3},\tl{66.7},\tl{67.6}) \\
& & DAGM & (\R{97.7},\R{89.9},\R{91.1}) & (\tl{93.9},\B{87.2},\B{88.5}) & (\B{96.3},\tl{86.8},\tl{87.3}) \\
& & DTD-Syn. & (\B{98.0},\tl{97.0},\B{99.2}) & (\tl{96.8},\B{97.5},\tl{99.1}) & (\R{99.0},\R{98.6},\R{99.7}) \\
\cmidrule(l{-1pt}r{-1pt}){3-6}
& \multirow{6}{*}{Pixel}
& MVTec-AD & (\B{90.8},\B{44.3},\B{43.0},\B{87.5}) & (\tl{88.5},\tl{37.3},\tl{34.4},\tl{84.3}) & (\R{92.6},\R{46.9},\R{45.3},\R{89.5}) \\
& & VisA & (\B{95.9},\B{34.9},\tl{28.6},\tl{91.0}) & (\tl{95.6},\tl{34.2},\B{29.6},\R{92.3}) & (\R{96.1},\R{40.0},\R{35.6},\B{91.6}) \\
& & BTAD & (\tl{93.7},\tl{50.8},\tl{45.3},\B{82.2}) & (\R{96.3},\B{51.3},\B{49.7},\R{85.3}) & (\B{95.4},\R{59.4},\R{57.0},\tl{74.4}) \\
& & KSDD & (\tl{98.7},\B{52.4},\B{49.2},\B{96.6}) & (\R{99.7},\R{57.7},\R{56.1},\R{98.5}) & (\B{98.8},\tl{42.8},\tl{34.4},\tl{95.0}) \\
& & DAGM & (\R{95.8},\B{58.1},\B{58.0},\R{91.9}) & (\B{95.6},\R{63.2},\R{64.8},\B{91.8}) & (\tl{95.3},\tl{58.0},\tl{57.5},\tl{91.1}) \\
& & DTD-Syn. & (\tl{98.5},\tl{69.9},\tl{75.4},\tl{95.2}) & (\B{99.1},\B{73.6},\B{80.4},\B{96.6}) & (\R{99.4},\R{79.7},\R{87.4},\R{97.8}) \\
\midrule
\multirow{5}{*}{Medical}
& \multirow{3}{*}{Image}
& BUSI & (\R{85.6},\R{92.2},\B{95.5}) & (\tl{81.0},\B{91.5},\tl{95.0}) & (\B{83.8},\tl{91.2},\R{95.6}) \\
& & OCT17 & (\R{93.9},\R{92.1},\R{98.0}) & (\B{92.9},\B{90.8},\B{97.8}) & (\tl{91.9},\B{90.8},\tl{97.4}) \\
& & HIS & (\B{64.6},\R{70.5},\B{59.3}) & (\R{65.3},\B{70.0},\R{61.4}) & (\tl{60.8},\tl{68.7},\tl{57.4}) \\
\cmidrule(l{-1pt}r{-1pt}){3-6}
& \multirow{2}{*}{Pixel}
& BUSI & (\B{83.3},\B{45.5},\B{42.6},\B{77.4}) & (\tl{79.5},\tl{36.8},\tl{31.7},\tl{69.3}) & (\R{87.6},\R{46.6},\R{43.6},\R{77.9}) \\
& & ISIC & (\tl{89.9},\tl{73.2},\tl{78.1},\tl{82.1}) & (\B{93.2},\B{78.9},\B{84.3},\B{87.3}) & (\R{94.3},\R{79.7},\R{86.2},\R{88.3}) \\
\bottomrule
\end{tabular*}
\caption{Backbone ablation for GLP-AD. CLIP and DINOv2 use \(518\times518\) inputs, whereas RADIO uses \(768\times768\).
Image-level results are reported as (AUROC, \(F_1\)-max, AP), and pixel-level results as (AUROC, \(F_1\)-max, AP, PRO).
Bold and \underline{underline} indicate the best and second-best results, respectively.}
\label{tab:supp-backbones}
\end{table*}

\section{Additional Component Ablations}
\label{sec:supp-ablation}

\subsection{Global Voter Layer Combination}

To identify the most informative layers for image-level classification, we evaluate five combinations, all sharing the same frozen Stage~1 checkpoint.
Table~\ref{tab:supp-voter-layers} reports the standalone Global Voter and fused image-level results.

\begin{table}[t]
\centering
\small
\setlength{\tabcolsep}{1.7pt}
\begin{tabular}{lcccccc}
\toprule
\multirow{2}{*}{Layers}
& \multicolumn{3}{c}{Global Voter}
& \multicolumn{3}{c}{Fusion} \\
\cmidrule(lr){2-4}
\cmidrule(lr){5-7}
& AUROC & \(F_1\)-max & AP
& AUROC & \(F_1\)-max & AP \\
\midrule
\{24\} & 82.5 & 81.0 & 85.1 & 85.9 & 83.2 & 88.5 \\
\{21,24\} & 84.7 & 82.4 & \textbf{87.0}
& \textbf{86.6} & 83.6 & \textbf{89.0} \\
\{18,21,24\} & 84.0 & 82.1 & 86.3 & 86.4 & 83.5 & 88.8 \\
\{15,18,21,24\} & 84.1 & 81.9 & 85.9 & 86.5 & 83.5 & 88.9 \\
\{12,15,18,21,24\} & \textbf{84.9} & \textbf{82.7} & \textbf{87.0}
& 86.5 & \textbf{83.7} & \textbf{89.0} \\
\bottomrule
\end{tabular}
\caption{Global Voter layer-combination ablation. Global Voter denotes
the standalone voter score, whereas ``Fusion'' combines it with the
map-derived score.}
\label{tab:supp-voter-layers}
\end{table}

The final layer alone is competitive; in particular, the five-layer set \(\{12,15,18,21,24\}\) achieves the best standalone-voter AUROC of 84.9.
The compact set \(\{21,24\}\) achieves the best fused AUROC of 86.6 and ties the best fused AP, indicating useful image-level evidence without a uniform gain from adding more layers.

\subsection{Glocal Refiner MLP Structure}
\label{sec:supp-mlp-structure}

To assess the Glocal Refiner's projection architecture, we evaluate eight variants on VisA using the training protocol in Section~\ref{sec:supp-implementation}; the variants vary output dimension (64, 128, 256), depth (2--4 layers), and contraction shape (Table~\ref{tab:supp-mlp-structure}).

\begin{table*}[t]
\centering
\fontsize{9pt}{10pt}\selectfont
\setlength{\tabcolsep}{2.0pt}
\begin{tabular}{lrrrrrrrr}
\toprule
\multirow{2}{*}{MLP Structure}
& \multirow{2}{*}{Params}
& \multicolumn{4}{c}{Pixel-Level}
& \multicolumn{3}{c}{Image-Level} \\
\cmidrule(lr){3-6}
\cmidrule(lr){7-9}
& & AUROC & \(F_1\)-max & AP & PRO
& AUROC & \(F_1\)-max & AP \\
\midrule
\multicolumn{9}{l}{\textit{Output dimension}} \\
{[}1024, 512, 256, 64]  & 2.72M & 95.8 & 35.5 & 29.4 & 90.9 & 83.5 & 81.0 & 87.0 \\
{[}1024, 512, 256, 128] & 2.89M & 95.9 & 34.9 & 28.6 & 91.0 & 85.3 & 82.6 & 88.0 \\
{[}1024, 512, 256, 256] & 3.42M & 95.5 & 33.9 & 28.0 & 90.8 & 84.9 & 82.0 & 87.5 \\
\midrule
\multicolumn{9}{l}{\textit{Depth}} \\
{[}1024, 128]            & 0.66M & 95.4 & 33.5 & 26.8 & 91.1 & 85.5 & 83.1 & 87.7 \\
{[}1024, 1024, 128]      & 4.86M & 95.8 & 35.3 & 29.5 & 91.0 & 83.8 & 81.2 & 86.7 \\
{[}1024, 256, 128]       & 1.31M & 95.5 & 33.3 & 27.1 & 91.0 & 84.7 & 82.0 & 87.1 \\
\midrule
\multicolumn{9}{l}{\textit{Contraction shape}} \\
{[}1024, 512, 512, 128]  & 3.55M & 95.7 & 34.5 & 29.0 & 90.9 & 83.6 & 80.8 & 86.8 \\
{[}1024, 768, 512, 128]  & 5.12M & 95.8 & 35.2 & 29.2 & 90.8 & 84.3 & 81.5 & 87.3 \\
\bottomrule
\end{tabular}
\caption{Glocal Refiner MLP structure ablation on VisA under Stage~1, using MVTec-AD as the source dataset. Results are macro-averaged over the 12 VisA classes.}
\label{tab:supp-mlp-structure}
\end{table*}

The evaluated MLP structures have only a limited effect on pixel-level ranking: AUROC varies by 0.5 points, from 95.4 to 95.9, while PRO varies from 90.8 to 91.1. Pixel-level \(F_1\)-max ranges from 33.3 to 35.5, and AP ranges from 26.8 to 29.5, without a monotonic improvement as projection dimension or depth increases.

Image-level performance, however, favors relatively compact projections: image-level AUROC reaches 85.5 for the minimal two-layer variant [1024,128], whereas the largest evaluated variant obtains 84.3. We therefore retain [1024,512,256,128], which achieves the highest pixel-level AUROC of 95.9 and the second-highest image-level AUROC of 85.3, while maintaining competitive \(F_1\)-max and AP at both levels with 2.89M parameters.

\subsection{Global Voter Mapper Dimension}
\label{sec:supp-voter-mapper}

To determine whether the Global Voter's CLS token projection requires careful tuning, we compare five mapper configurations on VisA using the same frozen Stage~1 checkpoint.
The variants differ only in the projection applied to the CLS token before prototype comparison, with Stage~2 results reported in Table~\ref{tab:supp-voter-mapper}.

\begin{table*}[t]
\centering
\small
\setlength{\tabcolsep}{2.5pt}
\begin{tabular}{lrrrrrr}
\toprule
Mapper & Voter-AUROC & Voter-F1 & Voter-AP & Fusion-AUROC & Fusion-F1 & Fusion-AP \\
\midrule
Identity (1024-dim) & 82.8 & 80.7 & 85.4 & 85.5 & 82.7 & 88.2 \\
Linear\,\(\to\)\,64  & 84.5 & 82.2 & 86.4 & 86.6 & 83.8 & 89.0 \\
\textbf{Linear\,\(\to\)\,128} & \textbf{84.9} & \textbf{82.7} & \textbf{87.0} & 86.5 & 83.7 & 89.0 \\
Linear\,\(\to\)\,256 & 84.5 & 82.3 & 86.7 & 86.5 & 83.6 & 89.0 \\
MLP\,128\(\to\)128   & 84.3 & 82.3 & 86.5 & 86.4 & 83.7 & 88.8 \\
\bottomrule
\end{tabular}
\caption{Global Voter mapper ablation on VisA. All variants use the same frozen Stage~1 Glocal Refiner. Bold indicates the default Linear\(\to\)128 configuration.}
\label{tab:supp-voter-mapper}
\end{table*}

The Identity mapper, which directly uses the 1024-dim CLS token for cosine similarity without projection, yields a Voter-only AUROC of 82.8.
Moreover, all projection-based mappers improve the standalone Voter-AUROC by at least 1.5 points, reaching 84.3--84.9, with Linear\(\to\)128 achieving the highest standalone score and Linear\(\to\)64 the highest fused AUROC.
Across the four projection variants, Voter-AUROC varies by 0.6 points and Fusion-AUROC by 0.2 points. 
The fused score is largely insensitive to the mapper dimension once projection is applied.
The two-layer MLP (128\(\to\)128) underperforms the single linear layer on all six metrics, suggesting that additional capacity and nonlinearity in the mapper offer no benefit for CLS token projection.

\subsection{Score Fusion Sensitivity}
\label{sec:supp-fusion-alpha}

The final image-level score combines the Glocal Refiner's map-derived score
and the Global Voter's prediction via a weighted average with a fixed weight
of \(\alpha=0.5\).

We evaluate image-level AUROC, \(F_1\)-max, and AP on VisA as the fusion weight \(\alpha\) varies from 0 (Glocal Refiner only) to 1 (Global Voter only), where
\(p_{\text{mix}} = (1-\alpha)\,p_{\text{gr}} + \alpha\,p_{\text{gv}}\).

Across the full sweep, AUROC varies within a 2.3-point band (84.9--87.2),
\(F_1\)-max within 1.8 points (82.6--84.4), and AP within 2.1 points
(87.0--89.1). At \(\alpha=0\), AUROC is 85.3; at \(\alpha=1\)
, AUROC is 84.9. All nine intermediate values of \(\alpha\) yield
higher AUROC than both endpoints, with the maximum at \(\alpha=0.8\) (87.2).
The default \(\alpha=0.5\) achieves 86.5, within 0.7 points of the VisA-specific
optimum. The specific optimal \(\alpha\) is dataset-dependent; \(\alpha=0.5\) is
retained as a uniform choice throughout the paper.

\section{Training Dynamics and Computational Statistics}
\label{sec:supp-efficiency}

\subsection{Inference Efficiency}

All efficiency measurements use CLIP ViT-L/14@336px, FP32 inference,
\(518\times518\) inputs, and a single NVIDIA GeForce RTX 3090 GPU.
Single-image latency and peak allocated GPU memory are measured with batch
size 1, whereas throughput is measured with batch size 8. Each runtime
experiment is independently repeated three times in a fresh process. FLOPs
cover the complete inference pathway, and the profiler reports no unsupported
operators. Total parameters include all instantiated model parameters, whereas
trainable parameters count those with \emph{requires\_grad=True}.

Table~\ref{tab:supp-efficiency} compares trainable parameters, single-image latency, and peak allocated GPU memory for AnomalyCLIP~\cite{anomalyclip}, AdaptCLIP-Zero~\cite{adaptclip}, VisualAD~\cite{visualad}, and GLP-AD.

\begin{table}[t]
\centering
\fontsize{9pt}{10pt}\selectfont
\setlength{\tabcolsep}{2.0pt}

\begin{tabular}{@{}lccc@{}}
\toprule
Method
& \makecell{Trainable\\Params (M) \(\downarrow\)}
& \makecell{Latency\\(ms/img) \(\downarrow\)}
& \makecell{Peak Mem.\\(GiB) \(\downarrow\)} \\
\midrule
AnomalyCLIP
& 5.555
& \(119.514\pm0.142\)
& 2.004 \\

AdaptCLIP-Zero
& \textbf{0.609}
& \(120.472\pm0.120\)
& 2.001 \\

VisualAD
& 31.523
& \(90.544\pm0.543\)
& 1.372 \\

GLP-AD
& 3.547
& \(\mathbf{85.198\pm0.896}\)
& \textbf{1.278} \\
\bottomrule
\end{tabular}

\caption{Additional inference-efficiency statistics under the same hardware,
visual backbone, input resolution, and numerical precision as the main-paper
comparison. Latency is reported as mean \(\pm\) standard deviation over three
independent runs.}
\label{tab:supp-efficiency}
\end{table}

GLP-AD achieves the lowest single-image latency and peak allocated GPU memory
among the evaluated methods.
Compared with VisualAD, it reduces latency by 5.90\% and peak memory by 6.85\%, while using 88.75\% fewer trainable parameters.
Compared with AnomalyCLIP, it reduces latency by 28.71\% and peak memory by 36.23\%.

\subsection{Prototype Evolution and Layer Aggregation}

\begin{figure}[!t]
\centering
\includegraphics[width=\columnwidth]{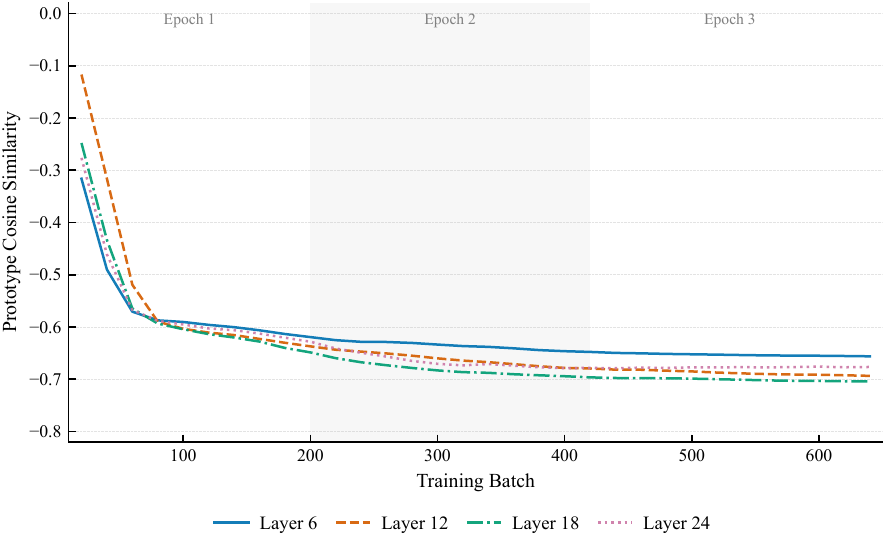}
\caption{Per-layer prototype cosine similarity during Stage~1 training on MVTec-AD with the CLIP ViT-L/14@336px backbone. Curves correspond to Layers~6, 12, 18, and 24.}
\label{fig:supp-proto-sim}
\end{figure}

\begin{figure}[t]
\centering
\includegraphics[width=\columnwidth]{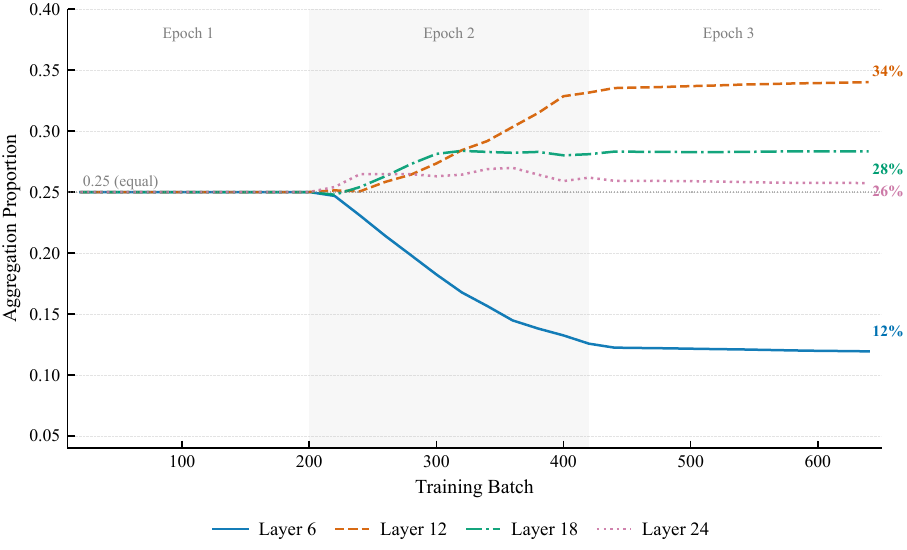}
\caption{
Per-layer aggregation proportion during Stage~1 training.}
\label{fig:supp-fusion-prop}
\end{figure}

Figure~\ref{fig:supp-proto-sim} shows that the global and local prototypes progressively diverge during Stage~1 training.
Notably, after layer aggregation is unfrozen, Layer~12 becomes dominant while Layer~6 is suppressed (Figure~\ref{fig:supp-fusion-prop}); the weights stabilize by the end of Epoch~2.

\section{Mechanism Analysis}
\label{sec:supp-mechanism}

\subsection{Layer-wise Glocal Evidence}

\begin{figure*}[p]
\centering
\includegraphics[width=\textwidth]{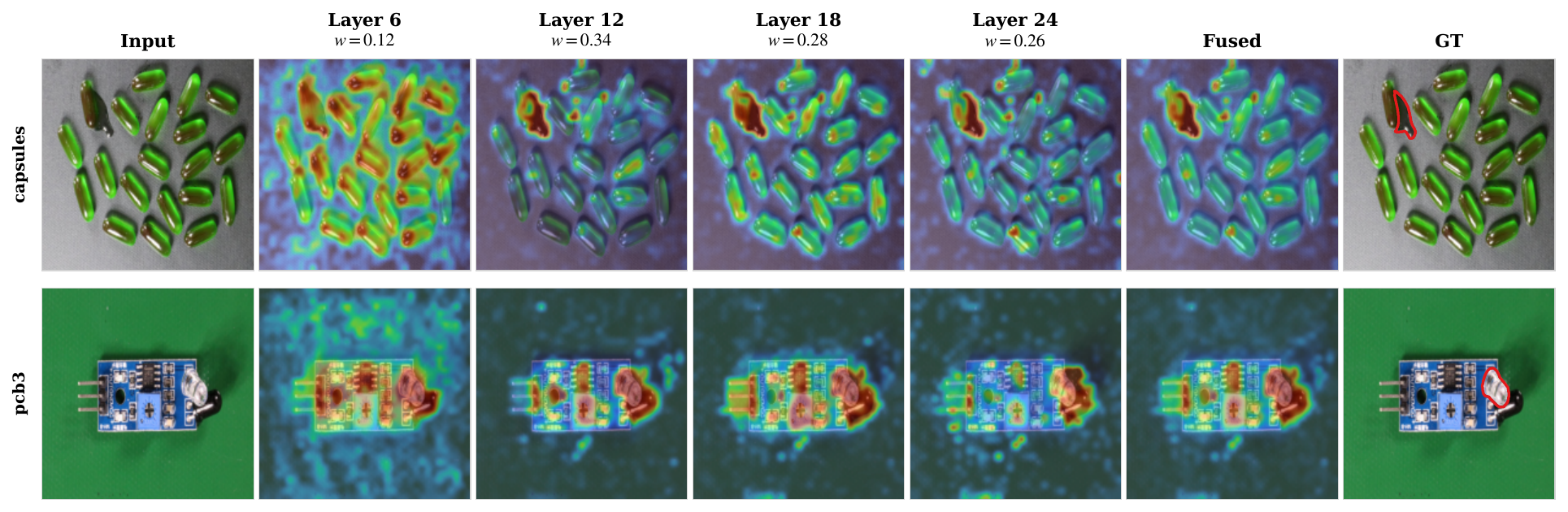}
\caption{Illustrative layer-wise glocal evidence on two VisA samples. Panels
show anomaly evidence from layers 6, 12, 18, and 24 with their learned
normalized weights, followed by the fused map and ground truth.}
\label{fig:supp-layerwise}
\end{figure*}

Figure~\ref{fig:supp-layerwise} illustrates complementary evidence on two VisA examples: Layer~6 captures fine-grained textures, Layer~12 provides intermediate-scale localization, and Layers~18 and~24 contribute coarser semantic evidence. Their learned aggregation produces the final fused map.

\subsection{Feature-Space Visualization}
\label{sec:supp-pca}

\begin{figure*}[p]
\centering
\includegraphics[width=\textwidth]{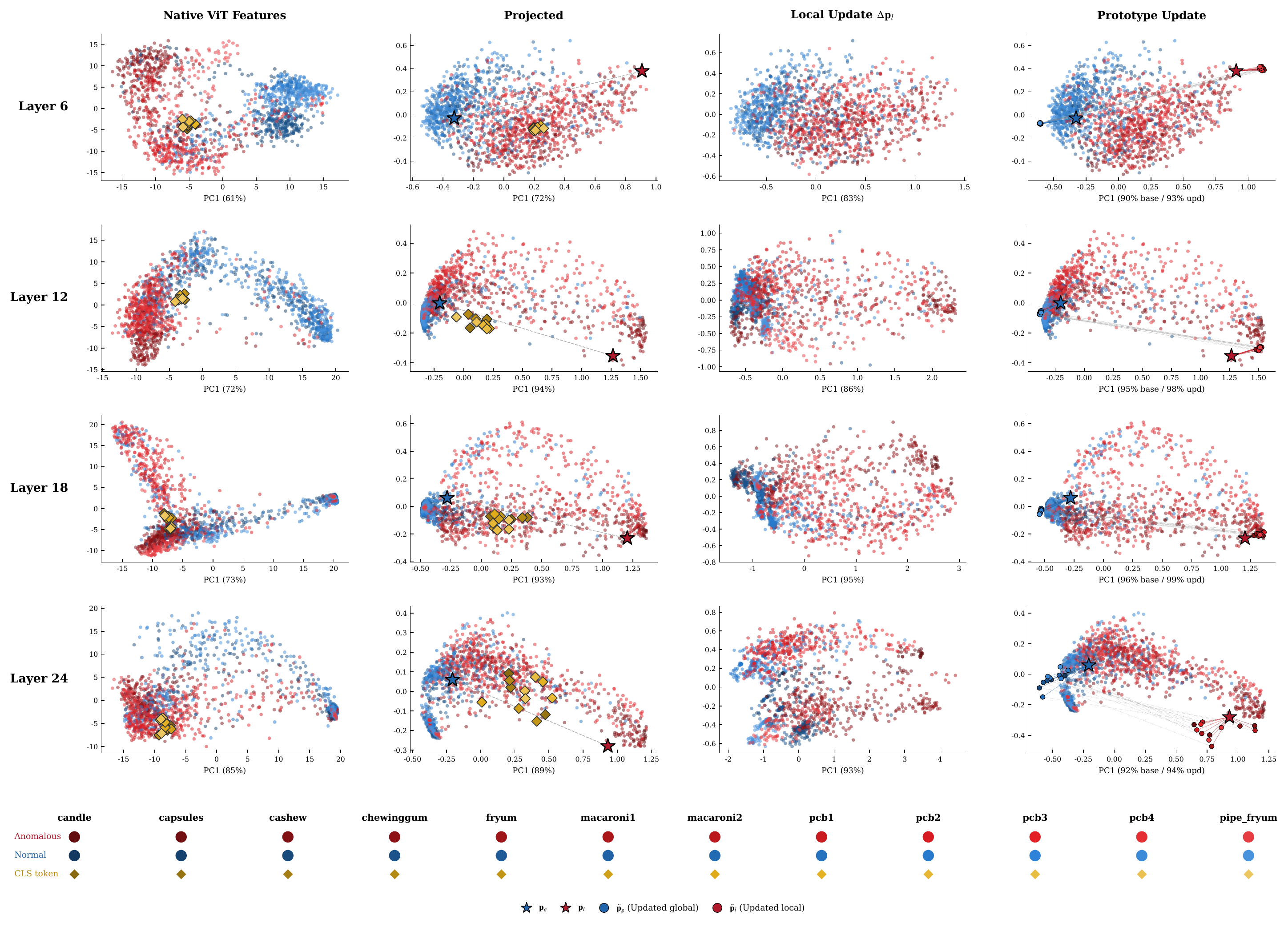}
\caption{PCA visualization of Glocal Refiner feature spaces.
Four columns per layer (L6, L12, L18, L24). Column~1: native ViT features
with native CLS tokens. Column~2: projected features with CLS tokens and
prototypes. Column~3: \(\Delta\mathbf{p}_l\) before \(\varepsilon\) scaling.
Column~4: base and updated prototypes per class.}
\label{fig:supp-pca}
\end{figure*}

Using the MVTec-AD-trained Stage~1 checkpoint, we extract patch features from 12 VisA test images (one per class, selecting the sample with the largest anomaly area). For each selected layer, we fit a 2D PCA on 1,632 balanced normal and anomalous patches, as visualized in Figure~\ref{fig:supp-pca}.

Native ViT features show partial normal/anomalous separation that improves with depth, with PC1 rising from 61\% at Layer~6 to 85\% at Layer~24. The MLP projection further raises PC1 to 89--94\% at Layers~12--24, with the largest gain at Layer~12. To quantify separability beyond PCA variance, we compare raw Layer~24 patch features with the concatenated projected features from all four selected layers on sampled patches from the VisA test set. The ratio of between-class squared distance to within-class scatter increases from 0.19 to 0.66, about 3.5 times.

The per-image CLS token falls between the normal and anomalous clusters in both feature spaces, consistent with its role as a global image summary. The local update direction \(\Delta\mathbf{p}_l\) also separates the two classes, with PC1 reaching 95\% at Layer~18.

Updated prototypes are systematically farther apart than their base counterparts, with the largest increase at Layer~18, where PC1 rises from 96\% to 99\%.

\section{Limitations}
\label{sec:supp-limitations}

% The main performance and ablation results are obtained from a single run using the predefined training and evaluation seeds.
% We therefore do not report confidence intervals or make statistical-significance claims for the reported accuracy differences.
% Only the controlled runtime measurements are repeated three times and reported as mean \(\pm\) standard deviation.

The current evaluation focuses on source-to-target transfer using fixed source-trained checkpoints. Although the benchmarks cover both industrial and medical imagery, they do not represent all possible acquisition conditions, anomaly types, or deployment environments.
In particular, image resolution, sensor characteristics, class prevalence, and anomaly scale may affect both image-level discrimination and pixel-level localization.

\end{document}